\documentclass[sigconf,screen]{acmart}

\usepackage{tikz}
\usepackage{amsmath}
\usepackage{multirow}
\usepackage{multicol}
\usepackage{enumitem}
\usepackage{graphicx}
\usepackage{filecontents}
\usepackage{xurl}
\usepackage{soul}
\usepackage{latexsym}
\usepackage{gensymb}
\usepackage{balance}
\usepackage{pifont}
\usepackage{anyfontsize}
\usepackage{xspace}
\usepackage{etoolbox}
\usepackage{subcaption}
\usepackage[finalnew]{./trackchanges}
\usepackage[normalem]{ulem}
\usepackage{tabu}
\usepackage{booktabs}
\usepackage{lipsum}
\usepackage{mwe}
\usepackage[english]{babel}
\usepackage[autostyle, english=american]{csquotes}
\MakeOuterQuote{"}
\usepackage{comment}
\usepackage{threeparttable}

\newcommand{\cherry}[1]{}
\newcommand{\NB}[1]{}

\newif\ifshowrevisions
\showrevisionsfalse 

\newcommand{\blue}[1]{%
  \ifshowrevisions{\color{blue}#1}\else#1\fi}

\newcommand{\zerodisplayskips}{%
  \setlength{\abovedisplayskip}{3pt}%
  \setlength{\belowdisplayskip}{3pt}%
  \setlength{\abovedisplayshortskip}{3pt}%
  \setlength{\belowdisplayshortskip}{3pt}}

\appto{\normalsize}{\zerodisplayskips}
\appto{\small}{\zerodisplayskips}
\appto{\footnotesize}{\zerodisplayskips}

\AtBeginDocument{%
  \providecommand\BibTeX{{%
    \normalfont B\kern-0.5em{\scshape i\kern-0.25em b}\kern-0.8em\TeX}}}

\newcommand{\ProjectName}{MindReadAR\xspace}

\newenvironment{myitemize}
  {\begin{list}{$\bullet$}
    {
      \setlength{\leftmargin}{0.15in}
      \setlength{\itemsep}{0.1\baselineskip}
      \setlength{\parsep}{0pt}
      \setlength{\topsep}{0pt}
      \setlength{\partopsep}{0pt}
    }
  }
  {\end{list}}

\copyrightyear{2027}
\acmYear{2027}
\setcopyright{cc}
\setcctype{by}
\acmConference[HRI '27]{Proceedings of the 2027 ACM/IEEE International Conference on Human-Robot Interaction}{March 08--12, 2027}{Santa Clara, CA, USA}
\acmBooktitle{Proceedings of the 2027 ACM/IEEE International Conference on Human-Robot Interaction (HRI '27), March 08--12, 2027, Santa Clara, CA, USA}
\acmDOI{10.1145/3833868.3874542}
\acmISBN{979-8-4007-2893-8/2027/03}

\begin{document}


\title{Become a MindReadAR: Improving Shared Mental Models during AR-HRC through Epistemically Informed AR Guidance}


\author{Christian Fronk}
\orcid{0009-0000-3343-4882}
\affiliation{%
  \institution{Duke University}
  \city{Durham}
  \state{NC}
  \country{USA}
}
\email{christian.fronk@duke.edu}

\author{Zhehan Qu}
\orcid{0009-0001-1997-3043}
\affiliation{%
  \institution{Duke University}
  \city{Durham}
  \state{NC}
  \country{USA}
}
\email{zhehan.qu@duke.edu}

\author{Nicola Bezzo}
\orcid{0000-0001-6627-5048}
\affiliation{%
  \institution{University of Virginia}
  \city{Charlottesville}
  \state{VA}
  \country{USA}
}
\email{nb6be@virginia.edu}

\author{Maria Gorlatova}
\orcid{0000-0002-5477-7830}
\affiliation{%
  \institution{Duke University}
  \city{Durham}
  \state{NC}
  \country{USA}
}
\email{maria.gorlatova@duke.edu}

\renewcommand{\shortauthors}{Christian Fronk, Zhehan Qu, Nicola Bezzo, and Maria Gorlatova}


\begin{abstract}
Shared mental models help collaborators communicate implicitly, but establishing them in human--robot collaboration may be difficult because expectations from human--human collaboration may not carry over. This can lead to failures during interactions such as object transfers, where users may stand outside the robot's field of view or present body poses that humans readily understand but a robot does not. We present \ProjectName, an AR-HRC system leveraging epistemic reasoning to estimate robot perceptual and interpretive constraints, translating these estimates into AR guidance to enhance shared mental models and implicit communication between human and robot, without any runtime headset-robot communication. We evaluated the system in a 30-participant user study using a Meta Quest 3 and Unitree Go2 in a hospital-style scenario. Compared to an unguided baseline, both 2D and spatial AR guidance improved shared mental model alignment and reduced workload; spatial FoV and Pose Guidance also reduced task completion time by 19.4\%. These findings show that AR guidance can make robot-specific constraints actionable without runtime robot communication.
\end{abstract}




\begin{teaserfigure}
\centering
\includegraphics[width=.85\textwidth,trim={0 40pt 0 0},clip, alt={Six photographic panels arranged in two rows of three, comparing human-to-robot object transfer without and with AR guidance. In the top row, (a) an overhead view shows a user standing near the Unitree Go2 robot quadruped, with annotations indicating that the user is too close and too far to the robot's right; (b) a side view shows the user holding an object with limited arm extension, highlighted by red shoulder, elbow, and wrist markers; and (c) the user holds out the object while the robot moves away without completing the transfer. In the bottom row, (d) a headset-wearing user stands within a yellow floor outline representing the robot's estimated field of view; (e) overlapping spatial skeletons indicate the current pose in orange, target pose in blue, and matched joints in green; and (f) the user places an object into the robot's pickup container.}]{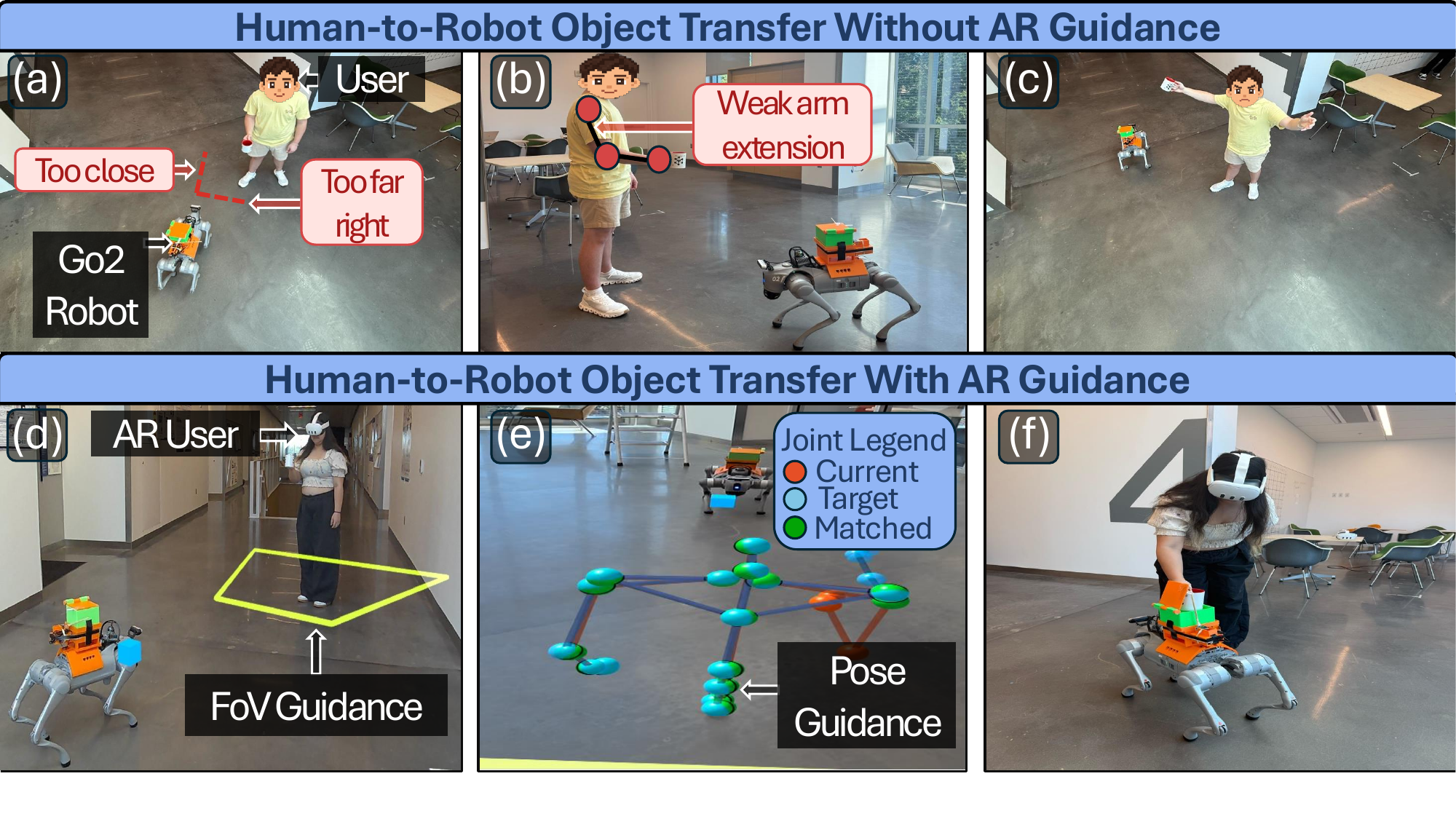}
\caption{\ProjectName supports shared mental models by making robot constraints actionable. (a) Without guidance, a user may stand outside the robot's FoV, or (b) present a pose whose meaning is unclear to a robot, (c) resulting in a failed transfer. (d) \ProjectName provides FoV Guidance to help the user position within the robot's FoV, and (e) Pose Guidance directs the user toward minimal pose changes that are more likely to be understood. (f) After following guidance, the robot recognizes the user's intent, and the user transfers the item to the robot.}
\label{fig:teaser}
\Description{Six photographic panels arranged in two rows of three, comparing human-to-robot object transfer without and with AR guidance. In the top row, (a) an overhead view shows a user standing near the Unitree Go2 robot quadruped, with annotations indicating that the user is too close and too far to the robot's right; (b) a side view shows the user holding an object with limited arm extension, highlighted by red shoulder, elbow, and wrist markers; and (c) the user holds out the object while the robot moves away without completing the transfer. In the bottom row, (d) a headset-wearing user stands within a yellow floor outline representing the robot's estimated field of view; (e) overlapping spatial skeletons indicate the current pose in orange, target pose in blue, and matched joints in green; and (f) the user places an object into the robot's pickup container.}
\end{teaserfigure}

\maketitle
\hypersetup{
  pdfauthor={Christian Fronk, Zhehan Qu, Nicola Bezzo, Maria Gorlatova},
  pdfkeywords={Mixed/Augmented Reality, Human-Robot Collaboration, Shared Mental Models, Epistemic Reasoning}
}


\section{Introduction} 
\label{sec:introduction}
In human--human collaboration, shared mental models help collaborators anticipate one another \blue{and communicate implicitly}~\cite{mathieu2000influence,knepper2017implicit}. However, differences in sensing, reasoning, and physical capabilities between humans and robots can make expectations formed during human--human collaboration unreliable in human--robot collaboration (HRC)~\cite{knepper2017implicit,HRI_26_Communicate_Robot_Ability_with_AR_Affordances}, making it difficult to establish shared mental models and effective implicit communication.


Human-to-robot \blue{object transfers} expose these challenges through two forms of mismatch. \emph{Perceptual mismatch} occurs when users misjudge what the robot can perceive, such as assuming a human-like field of view (FoV)~\cite{IJSR_26_Indicate_Robot_Vision_With_AR}; \emph{interpretive mismatch} occurs when users mispredict how the robot will interpret their behavior, such as presenting a pose \blue{whose communicative intent is} obvious to a human but the \blue{robot will not recognize}. These mismatches are of particular concern in hospital logistics, where delays in \blue{transfers} can impede timely care~\cite{valner2022scalable,Li2026HospitalLogisticsRobots}. Prior research has largely addressed such challenges by improving robot capabilities~\cite{pan2017automated,kwan2020gesture,zhang2023flexible,wang2024genh2r,khanna2026early,pang2025stereo}. However, increasingly sophisticated robot capabilities can impose computational demands, while offloading introduces network dependence and latency~\cite{chinchali2021network}, and learned models may behave unreliably in deployment~\cite{dixit2025perceive,dewangan2024realtime}. Supporting human adaptation offers a complementary way to address mismatches, such as by visualizing robot capabilities~\cite{IJSR_26_Indicate_Robot_Vision_With_AR}, but many existing methods require runtime access to robot-side information. Reducing this dependency can simplify deployment across heterogeneous robots and is relevant in healthcare, where cybersecurity guidance emphasizes restricted access and segmentation of mission-critical systems~\cite{hhs2023hicp,rose2020zero}.

\blue{We therefore explore how to support human adaptation during HRC, but with robot information instead estimated via epistemic reasoning.} First-order reasoning can estimate robot perception, while second-order reasoning can estimate robot interpretation. While prior work has used such reasoning to model humans in support of robot adaptation~\cite{brooks2019building,tabrez2020survey}, we apply it in the complementary direction, modeling the robot to guide human adaptation. Augmented reality (AR) is well-suited to this approach because it can sense the user, robot, and environment while presenting information directly within the  workspace as intuitive spatial guidance~\cite{ISMAR_23_Convey_Robot_State_Intent,ICRA_2022_Convey_Arm_Intent,fronk2026artoo,HRI_26_Communicate_Robot_Ability_with_AR_Affordances}.

We introduce \ProjectName, an AR-HRC system that acts as an epistemic mediator to \blue{support shared mental models and implicit human-robot communication} without runtime robot--headset communication. \ProjectName estimates and visualizes the robot's FoV to support perceptual alignment, and its Robot Model of Human Estimator (RMHE) estimates how the robot will interpret user pose to support interpretive alignment. Trained on a custom dataset, the RMHE achieved 95.83\% balanced agreement with the robot model. When transfer intent is unlikely to be recognized, \ProjectName uses counterfactual optimization to identify minimal pose changes predicted to alter the robot's interpretation and presents them as AR guidance. We evaluate \ProjectName with a Meta Quest 3 and Unitree Go2 in an IRB-approved study with 30 participants performing \blue{a hospital-inspired logistics task with object transfers.} Guidance improved alignment while reducing workload across all guidance conditions. Spatial FoV + Pose guidance also reduced task completion time by 19.4\% relative to No guidance.

In summary, our main contributions are the following:
\vspace{-0.02cm}
\begin{myitemize}
\item We introduce \ProjectName, an AR-HRC system that supports shared mental models by estimating whether a robot will perceive and correctly interpret human implicit communication.
\item \ProjectName uses epistemic reasoning to generate AR guidance without runtime access to robot-side state, \blue{helping users adapt during object transfers by positioning themselves within the robot's FoV and making minimal pose adjustments predicted to improve recognition of their implicit communication.}
\item We evaluate \ProjectName in a 30-participant hospital-inspired study, finding that guidance significantly improved shared mental model alignment and reduced workload; FoV + Pose Guidance also significantly reduced task completion time by 19.4\%.
\end{myitemize}
\vspace{0.1cm}



\section{Related Work}
\label{sec:relatedwork}

\noindent\textbf{Shared Mental Models, Epistemic Reasoning, and Adaptation in HRC.}
Shared mental models help collaborators understand one another and communicate implicitly~\cite{mathieu2000influence,entin1999adaptive,mohammed2010metaphor,gervits2020genuine}. Epistemic reasoning provides a framework for reasoning about knowledge supporting these models: first-order reasoning concerns another collaborator’s state or capabilities, while second-order reasoning concerns how the collaborator interprets the reasoning agent~\cite{tabrez2020survey,brooks2019building}. In HRC, these concepts have been applied to cross-training~\cite{nikolaidis2015improved}, shared mental model representations~\cite{gervits2020genuine}, second-order models of human understanding~\cite{brooks2019building,parekh2025highlevel}, nested belief reasoning~\cite{bramblett2023epistemic,reasoner2025attention}, and mental-model-aware robot explanations~\cite{gebelli2025personalised,Luebbers2024MentalModelAR}.

However, these approaches have remained predominantly robot-centric, reasoning about the human to inform robot behavior. Other studies have investigated reciprocal adaptation and AR-based coordination~\cite{nikolaidis2015improved,Luebbers2024MentalModelAR}, but have not used estimates of both what the robot can perceive and how it will interpret the human as the basis for guidance. \ProjectName applies epistemic reasoning in this complementary direction, estimating the robot's perception and interpretation of the user's behavior to guide human adaptation.

\noindent\textbf{\blue{Human-to-Robot Object Transfers and Intent Recognition.}}
\blue{In human-to-robot \blue{object transfers}, shared mental model failures, \blue{including misunderstandings of intent to initiate,} can reduce team efficiency and fluency~\cite{strabala2013seamless,grigore2013joint,tulbure2026task}. \blue{While explicit communication, such as speech, can assist transfer coordination, implicit communication allows collaborators to coordinate through intuitive behaviors, such as reaching motions and body orientation~\cite{strabala2013seamless,ortenzi2021object}. Supporting such communication may then enable more fluid collaboration by reducing overt coordination~\cite{grigore2013joint,knepper2017implicit}.} However, much prior research on object transfers focuses on coordinating the transfer once intent is established, including improving robot timing, positioning~\cite{liu2021object,leusmann2025understanding}, and adaptation to human motion~\cite{zhang2023flexible,wang2024genh2r}. 	Relatively few studies address the recognition of human transfer intent~\cite{pan2017automated,kwan2020gesture,khanna2026early}, \blue{a challenge that extends to conventional handoffs and other forms of object transfer, such as placement into a robot compartment. Moreover, existing approaches largely place the burden of adaptation on the robot~\cite{pan2017automated,kwan2020gesture,khanna2026early}, overlooking opportunities to complement robot capabilities through human adaptation.}

AR offers a means of supporting human adaptation during transfer initiation, \blue{building on its demonstrated utility for coordination during object transfers. Newbury et al.~\cite{trust} visualize the robot's perceived object pose and intended grasp, while Faris et al.~\cite{IRAL_26_Virtual_Model_Control_Handoffs_with_AR} use AR to facilitate human hand pose and robot motion adaptation during handoffs. However, both approaches primarily support coordination during the execution of a transfer rather than the implicit communication used to initiate it.} \blue{Our work complements these approaches by guiding human adaptation during transfer initiation, helping users adjust their positions and poses so their implicitly communicated intent is more likely to be perceived and recognized.}}

\noindent\textbf{AR Guidance for Human--Robot Collaboration.}
A key strength of AR is its ability to embed relevant virtual information directly within the environment, enabling intuitive spatial guidance~\cite{SUI_24_TAGGAR,ISMAR_24_XaiR,UIST_25_Guided_Reality}. AR systems have also provided pose and motion guidance through techniques such as pose avatars, motion cues, and corrective feedback~\cite{DIS_21_CameraReady_Posture_Guidance,CHI_21_Situated_AR_Basketball,CHI_23_FlowAR_Yoga,UIST_24_avaTTAR,ISMAR_25_AR_Motion_Guidance,CHI_26_ViSTAR}. In HRC, AR has supported collaboration by visualizing robot state and intent~\cite{ISMAR_23_Convey_Robot_State_Intent,ICRA_2022_Convey_Arm_Intent,fronk2026artoo,Chan2025AREyeGaze}, safety boundaries and workspace constraints~\cite{HRI_2023_Robot_SafetyZones_AR,ROMAN_2022_Virtual_Barriers,Choi_VRW_22_XR_Safe_HRC}, and robot capabilities~\cite{HRI_26_Communicate_Robot_Ability_with_AR_Affordances} \blue{including FoV~\cite{HRI_2018_Teleop_Indoors_Analytics_Comparison}.} AR guidance has also helped users improve ergonomics, navigate during collaboration, and modify demonstrations for robot learning and legibility~\cite{Pei_VRW_24_ARHRC_Ergonomics,Luebbers2024MentalModelAR,HRI_26_AR_Feedback_for_Robot_Teaching,UIST_2024_AR_Robot_Training,HRI_24_WorkspaceOptToImproveHumanPred}.

\blue{While research on AR motion guidance has investigated how to communicate movement goals effectively~\cite{ISMAR_25_AR_Motion_Guidance,yu2020perspective}, these goals are typically predefined rather than inferred from another agent's constraints.} Moreover, AR-HRC guidance that accounts for robot capabilities often relies on runtime access to robot information~\cite{Bavelos_24_AR_HRC_RoadMaintenance,Liu_26_AR_HRC_Guidance,Luebbers2024MentalModelAR,roboticassembly,IJSR_26_Indicate_Robot_Vision_With_AR,HRI_2018_Teleop_Indoors_Analytics_Comparison}. \blue{\ProjectName builds on prior techniques, but demonstrates a different means of generating guidance: estimating the robot's perception and interpretation through epistemic reasoning only, and using these estimates to create guidance on where users should position to be visible and how they should adapt their pose to better communicate their intent implicitly.}

\vspace{-5pt}
\section{System Design}
\label{sec:systemdesign}
\begin{figure}[t]
\centering
\includegraphics[width=0.93\linewidth,alt={System architecture organized into three blocks representing the Meta Quest 3, Edge Compute Unit, and Unitree Go2. Green components represent first-order epistemic reasoning about robot perception, and purple components represent second-order epistemic reasoning about robot interpretation. The headset's RGB Capture Manager sends images to YOLO and OSTrack on the compute unit, which supply tracking information to the Robot Orientation Estimator. The resulting robot heading is passed to the headset's Guidance Manager. The headset's Body Joint Tracker supplies joint positions to both the Guidance Manager and the Robot Model of Human Estimator. The latter supplies estimated recognition probabilities to the Counterfactual Pose Optimizer, which returns a counterfactual pose to the Guidance Manager. Separately, the Go2's Autonomous Navigation and Camera Manager provide activation signals and images to its Object Transfer Recognition Model, which signals the Pickup Container Controller upon recognition. No runtime connections are shown between the robot and the headset or compute unit.}]{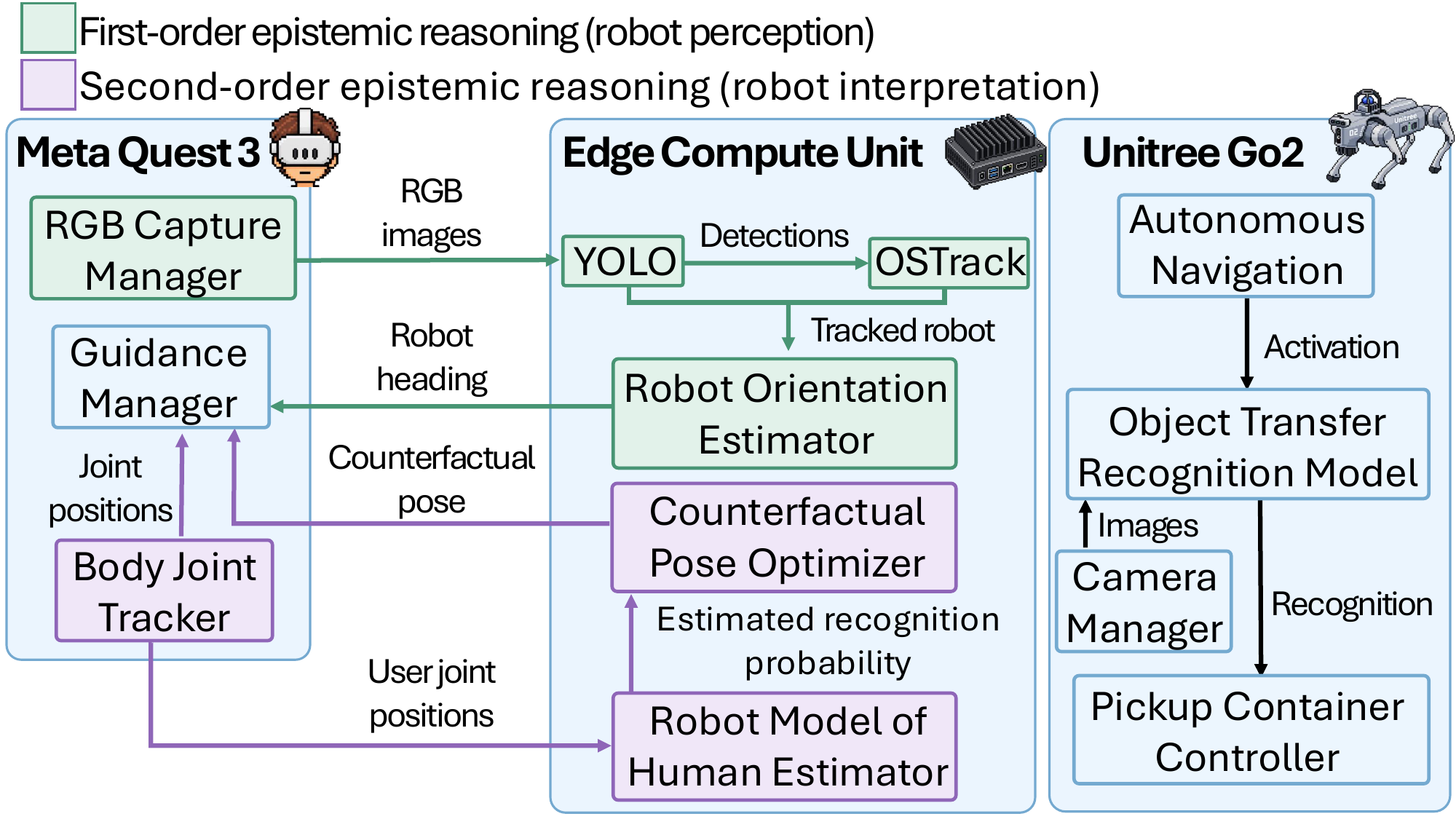}
\vspace{-0.4cm}
\caption{\ProjectName system diagram.}
\vspace{-0.6cm}
\label{system_diagram}
\Description{System architecture organized into three blocks representing the Meta Quest 3, Edge Compute Unit, and Unitree Go2. Green components represent first-order epistemic reasoning about robot perception, and purple components represent second-order epistemic reasoning about robot interpretation. The headset's RGB Capture Manager sends images to YOLO and OSTrack on the compute unit, which supply tracking information to the Robot Orientation Estimator. The resulting robot heading is passed to the headset's Guidance Manager. The headset's Body Joint Tracker supplies joint positions to both the Guidance Manager and the Robot Model of Human Estimator. The latter supplies estimated recognition probabilities to the Counterfactual Pose Optimizer, which returns a counterfactual pose to the Guidance Manager. Separately, the Go2's Autonomous Navigation and Camera Manager provide activation signals and images to its Object Transfer Recognition Model, which signals the Pickup Container Controller upon recognition. No runtime connections are shown between the robot and the headset or compute unit.}
\end{figure}

\ProjectName uses epistemic reasoning to estimate robot constraints and generate AR guidance to \blue{enhance shared mental models during HRC.} The architecture of \ProjectName is shown in Fig.~\ref{system_diagram}.

\vspace{-0.2cm}
\subsection{System Implementation}
\ProjectName consists of a Meta Quest 3 and an edge compute node. The Quest 3 runs a Unity application that collects headset observations, communicates these to the compute node for reasoning, and renders AR guidance. The compute node hosts a FastAPI~\cite{fastapi} service that receives observations and runs \ProjectName's RMHE and robot FoV estimation. \blue{Although the headset communicates with the compute node, neither requires runtime access to robot observations or state.} \ProjectName is deployed alongside a Unitree Go2, which operates on ROS2~\cite{macenski2022ros2} with SLAM Toolbox~\cite{slam_toolbox} and Nav2~\cite{nav2} and runs our \blue{Object Transfer Recognition Model}. 

\subsection{\blue{Object Transfer Dataset and Robot Model}}
\label{sec:handoff_dataset}

\begin{figure}[t]
\centering
\vspace{0.15cm}
\includegraphics[width=0.85\linewidth, alt={Two panels illustrating the dataset collection procedure. Panel (a) depicts nine participant sampling locations arranged in a three-by-three grid with 0.91-meter spacing. Dashed arrows indicate a serpentine collection sequence beginning at the upper-left location and ending at the lower-right location. An Intel RealSense D435i camera is positioned 3.05 meters from the front-center location. Panel (b) contains four photographs of a headset-wearing participant holding a mug. The two positive examples, marked with green checkmarks, show the participant offering the mug toward the camera while facing it directly or with a 30-degree body rotation. The two negative examples, marked with red prohibition symbols, show the participant displaying the mug without offering it or holding it neutrally near the torso.}]{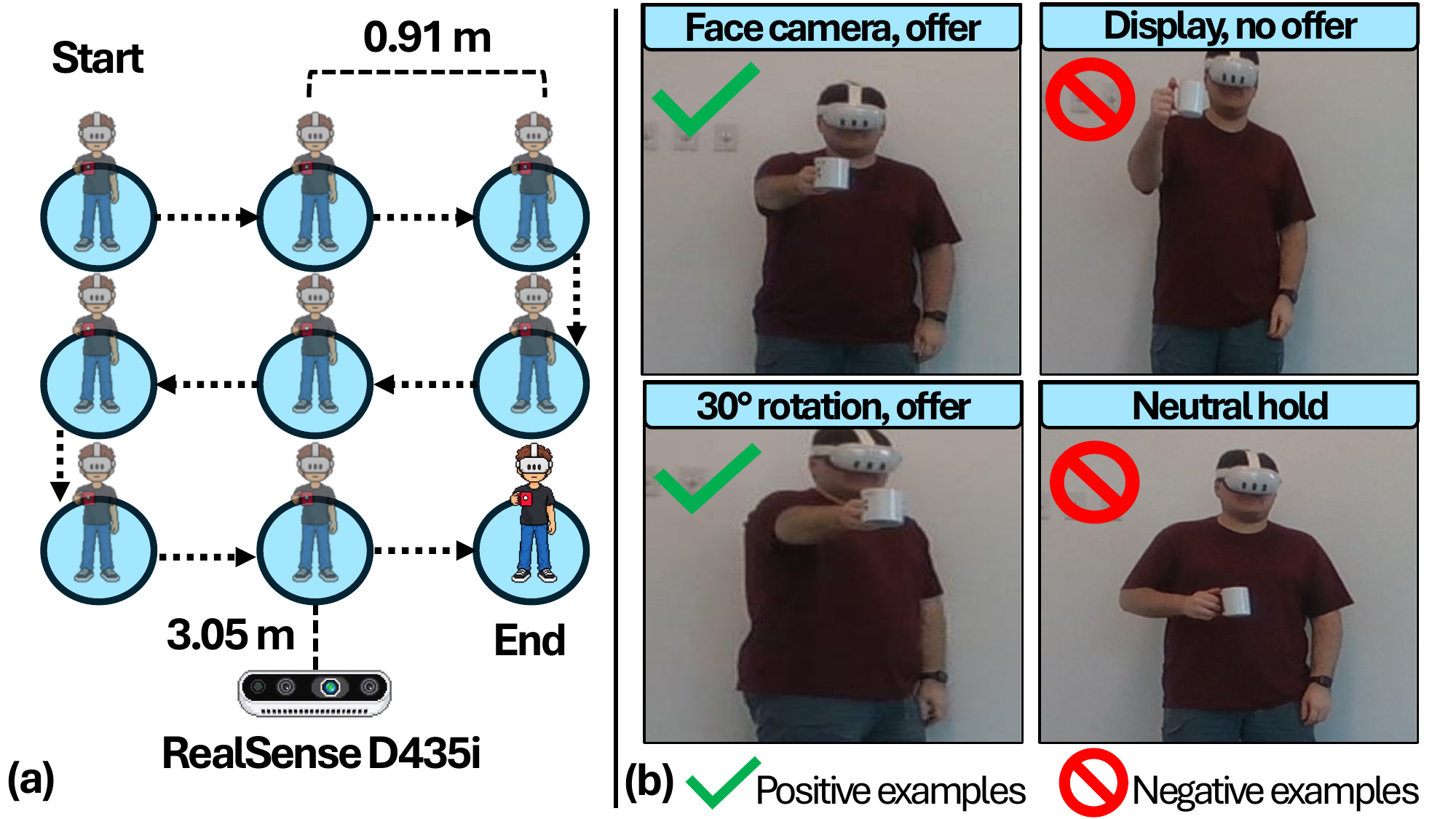}
\vspace{-0.4cm}
\caption{Dataset collection setup and examples. (a) Sampling grid and RealSense placement. (b) Pose variations captured at each location for an object in the right hand. \blue{Images are cropped for visibility.}}
\vspace{-0.6cm}
\label{handoff_dataset_setup_examples}
\Description{Two panels illustrating the dataset collection procedure. Panel (a) depicts nine participant sampling locations arranged in a three-by-three grid with 0.91-meter spacing. Dashed arrows indicate a serpentine collection sequence beginning at the upper-left location and ending at the lower-right location. An Intel RealSense D435i camera is positioned 3.05 meters from the front-center location. Panel (b) contains four photographs of a headset-wearing participant holding a mug. The two positive examples, marked with green checkmarks, show the participant offering the mug toward the camera while facing it directly or with a 30-degree body rotation. The two negative examples, marked with red prohibition symbols, show the participant displaying the mug without offering it or holding it neutrally near the torso.}
\end{figure}

\noindent\textbf{\blue{Object Transfer Dataset.}}
To train the \blue{Object Transfer Recognition Model} and RMHE, we collected 6,480 observations of \blue{30 participants (14 female, 46.7\%) holding poses displaying transfer and non-transfer intent.} Participants performed two positive and two negative poses at nine locations in a \(3\times3\) grid spaced 0.91~m apart, with an Intel RealSense D435i positioned 3.05~m from the front-center location (Fig.~\ref{handoff_dataset_setup_examples}(a)). Participants performed the poses with each hand using a mug, folder, and box. Positive examples offered the object toward the camera while facing it directly or with an approximately \(30^\circ\) body rotation; negative examples held the object neutrally near the torso or displayed it without offering the object (Fig.~\ref{handoff_dataset_setup_examples}(b)). This produced 216 observations per participant. Each observation paired RGB-D images with upper-body joint positions measured by the Quest 3, providing robot and headset-side observations of the same pose. The RGB-D observations were used to train the \blue{robot's Object Transfer Recognition Model}, whose outputs then served as RMHE training targets for the corresponding Quest observations.

\noindent\textbf{\blue{Object Transfer Recognition Model.}}
As shown in Fig.~\ref{system_diagram}, the Go2's camera manager supplies RGB-D observations to the \blue{robot's Object Transfer Recognition Model}, which estimates \blue{whether a user is intending to offer an object for transfer based on the implicit communication within their pose}. We implement this model as a binary classifier that maps an RGB-D observation to a \blue{transfer intent recognition probability, referred to as the robot recognition probability.} RTMPose~\cite{jiang2023rtmpose} first extracts 11 upper-body COCO-format keypoints and their confidence scores from a person-centered crop, with coordinates expressed relative to the shoulder midpoint. The model combines these features with head yaw, pitch, and roll estimated using HopeNet~\cite{ruiz2018finegrained} with pretrained weights from Kwan et al.~\cite{kwan2020gesture}, a 512-D embedding from an ImageNet-pretrained ResNet-18~\cite{he2016deep}, and depth at the shoulders, elbows, and wrists. Together, these features form a 554-D representation classified with TabM~\cite{gorishniy2025tabm}.

\noindent\textbf{\blue{Object Transfer Recognition Model Evaluation.}}
We evaluated the robot's model using leave-one-participant-out cross-validation to measure generalization. The model achieved 94.70\% balanced accuracy (95\% CI: 92.64--96.45\%) at a decision threshold of 0.50 and 94.08\% at the 0.70 deployment threshold.

\subsection{Robot FoV Estimation}
We next use headset-side observations to provide \ProjectName's first-order estimate of the robot's perception, as shown in Fig.~\ref{system_diagram}. 

\noindent\textbf{Robot Detection and Tracking.}
We fine-tuned a pretrained Ultralytics YOLO26-S detector~\cite{jocher2026yolo26} to detect the Go2 in Quest 3 RGB images using a combination of a public Go2 dataset~\cite{unitree-go2-soavc_dataset} and custom images. On the held-out test set, the detector achieved 99.45\% precision, 99.51\% recall, and 99.48\% mAP@50. Rather than running detection on every frame, we combine YOLO with OSTrack~\cite{ye2022ostrack}. Tracked bounding boxes are converted on the Quest to a 3D robot position which is supplied to the Robot Orientation Estimator.

\noindent\textbf{Robot Orientation Estimator.}
To estimate the Go2's forward direction, we fine-tuned Orient Anything V1~\cite{wang2025orientanything} on six Quest~3 data-collection sessions spanning viewpoints around the robot. Training targets were defined from the Quest camera position, robot center, and a reference point along the robot's forward direction as the signed horizontal orientation $\alpha=\operatorname{SignedAngle}(\mathbf{d}{c\rightarrow r},\mathbf{d}{r},\mathbf{\hat{y}})$, where $0^\circ$, $\pm90^\circ$, and $\pm180^\circ$ correspond to rear, side, and frontal views, respectively. At runtime, the model estimates the robot's orientation relative to the headset from an RGB observation alone. The model predicts a 360-bin orientation distribution whose circular mean gives the relative yaw. Combining the relative yaw with the Quest-derived camera-to-robot direction yields the robot's world-frame forward direction, which, together with its estimated 3D position and known camera parameters, defines the estimated FoV.


\noindent\textbf{Orientation Estimator Evaluation.}
We evaluated the estimator using six-fold leave-one-session-out cross-validation across 9,820 held-out predictions, yielding a macro-average MAE of $6.27^\circ$ and median error of $3.01^\circ$, with 92.3\% within $10^\circ$ of ground truth.

\subsection{Robot Model of Human Estimator}
We then use second-order epistemic reasoning to estimate whether the robot will \blue{correctly interpret the user's implicit communication, specifically their intent to perform an object transfer.} We introduce the RMHE for this purpose. \blue{The RMHE learns to approximate the robot recognition probability from headset-side observations alone. We refer to its output as the estimated recognition probability.} 


\begin{figure}[t]
\centering
\vspace{0.15cm}
\includegraphics[width=0.97\linewidth, alt={Three panels illustrating the RMHE inference pipeline and its associated guidance visualizations. Panel (a) shows a 63-dimensional representation of user joint positions and a 3-dimensional representation of head orientation. The joint positions are additionally projected onto a local body plane to produce 42 additional features. These representations are concatenated into a 108-dimensional input to a TabM classifier, whose ensemble mean provides the estimated recognition probability. An illustrated probability indicator displays an example value. Panel (b) shows a headset view containing two fixed pose guidance panels with skeletons viewed from different perspectives, alongside a minimap indicating the spatial relationship between the user, robot, and estimated robot field of view. Panel (c) shows overlapping upper-body skeletons rendered spatially above the floor, with orange current joints, blue target joints, and green matched joints.}]{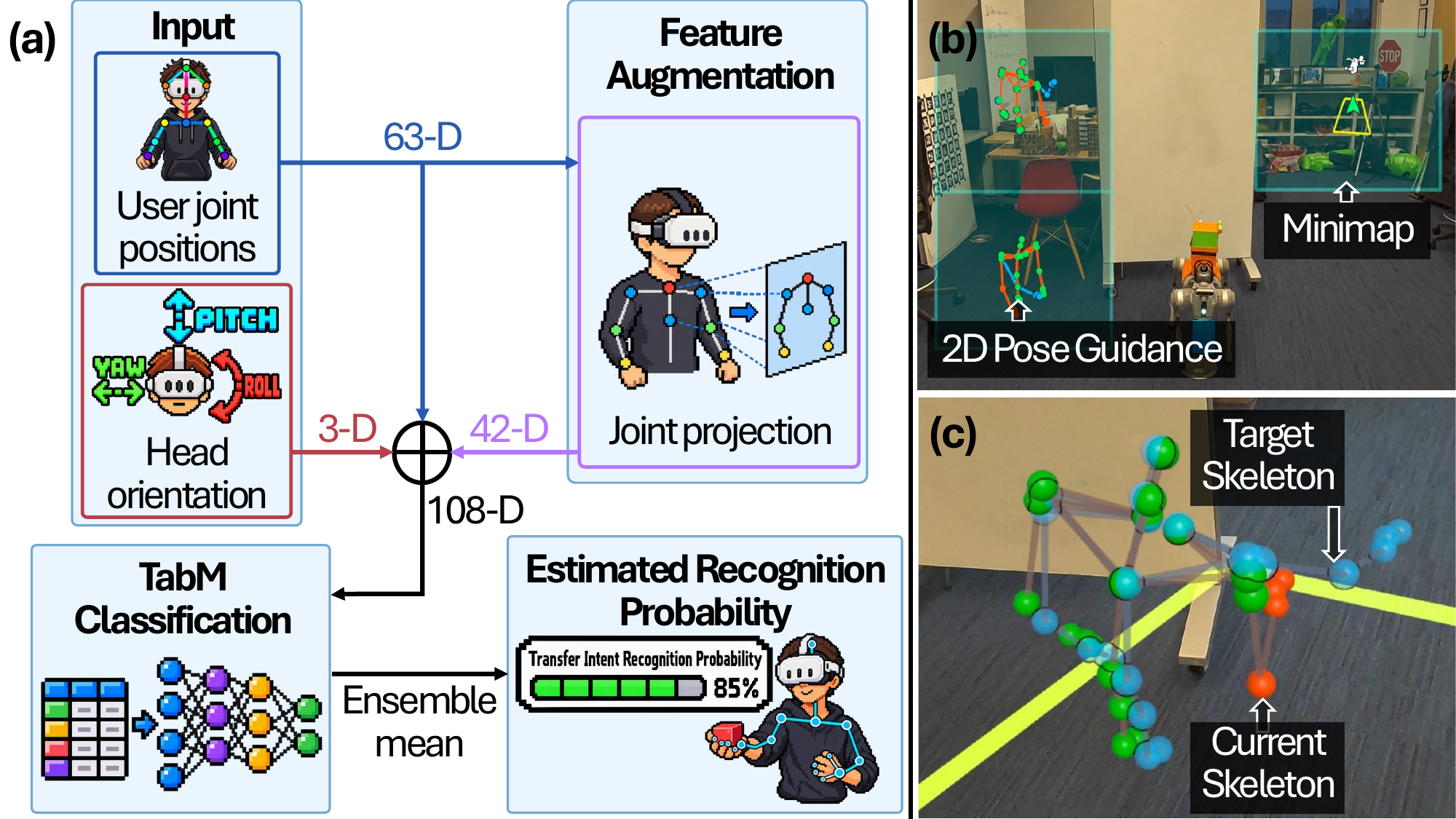}
\vspace{-0.3cm}
\caption{(a) RMHE inference pipeline. (b) Headset-fixed 2D pose guidance and minimap displaying robot, user, and estimated FoV. (c) Spatial Pose Guidance showing the current and target skeletons.}
\vspace{-0.6cm}
\label{rmhe_diagram}
\Description{Three panels illustrating the RMHE inference pipeline and its associated guidance visualizations. Panel (a) shows a 63-dimensional representation of user joint positions and a 3-dimensional representation of head orientation. The joint positions are additionally projected onto a local body plane to produce 42 additional features. These representations are concatenated into a 108-dimensional input to a TabM classifier, whose ensemble mean provides the estimated recognition probability. An illustrated probability indicator displays an example value. Panel (b) shows a headset view containing two fixed pose guidance panels with skeletons viewed from different perspectives, alongside a minimap indicating the spatial relationship between the user, robot, and estimated robot field of view. Panel (c) shows overlapping upper-body skeletons rendered spatially above the floor, with orange current joints, blue target joints, and green matched joints.}
\end{figure}

During training, headset-side pose observations from our dataset are paired with the recognition probability produced by the robot's \blue{Object Transfer Recognition Model} for their corresponding RGB-D observations. The RMHE learns to reproduce robot model outputs from Quest-tracked poses (Fig.~\ref{rmhe_diagram}(a)) only, treating the robot model as a black box and requiring no runtime robot communication. The Body Joint Tracker extracts 21 upper-body joint positions from the Quest's body tracking output, which we express relative to the shoulder midpoint. We concatenate these with head pitch, yaw, and roll to form a 66-D pose representation. To make the input more analogous to the viewpoint-dependent image features of the robot's model, we also project the 21 joints onto a plane defined by the chest and shoulders, and concatenate the resulting 42-D vector with the 66-D representation to form the 108-D RMHE input. 

We classify this representation using TabM~\cite{gorishniy2025tabm}; the output gives the \blue{estimated recognition probability.} This serves as \ProjectName's second-order estimate of how the robot would interpret the user and is passed to the Counterfactual Pose Optimizer (Fig.~\ref{system_diagram}). 

\noindent\textbf{RMHE Evaluation.}
We evaluated the RMHE using leave-one-out cross-validation to measure how accurately it imitates the \blue{robot model}. Using a decision threshold of 0.50, we observed 95.83\% balanced agreement between the RMHE and the robot model. The MAE between their predicted \blue{probabilities} was 0.060.



\vspace{-6pt}
\subsection{Counterfactual Pose Optimization}
When the RMHE's \blue{estimated recognition probability} is low, the Counterfactual Pose Optimizer (Fig.~\ref{system_diagram}) searches for small pose changes predicted to improve recognition. To do this, we optimize 3D hand positions as hand adjustments are straightforward to follow and can be reconstructed into natural arm configurations.

Let $\mathcal{A}$ denote the set of active hands and let
$\boldsymbol{\delta}_s\in\mathbb{R}^3$ denote the displacement applied to hand
$s\in\mathcal{A}$, giving
$\boldsymbol{\delta}=[\boldsymbol{\delta}_s]_{s\in\mathcal{A}}$. For a hand position $\mathbf{h}_s$, each candidate target is $\mathbf{h}_s+\boldsymbol{\delta}_s$. The corresponding arm is reconstructed
using FABRIK~\cite{aristidou2011fabrik}. The shoulder remains fixed and arm segment lengths are preserved, while intermediate joints are
repositioned towards the hand target. Thus, joints besides the hands change only through
kinematic reconstruction and joints outside the active arm(s) remain
fixed. After reconstruction, RMHE input features are regenerated from the candidate pose. The pipeline from hand displacement to the RMHE's estimated recognition probability supports gradient-based optimization with Adam. Let $p(\boldsymbol{\delta})$ denote the \blue{estimated recognition probability} for the reconstructed pose. We optimize
\begin{equation}
\mathcal{L}(\boldsymbol{\delta}) =
\mathcal{L}_{\mathrm{move}}
+ \lambda_c \mathcal{L}_{\mathrm{cls}}
+ \lambda_r \mathcal{L}_{\mathrm{reach}}
+ \lambda_x \mathcal{L}_{\mathrm{cross}}
+ \lambda_f \mathcal{L}_{\mathrm{forward}},
\end{equation}

where the $\lambda$ terms weight the corresponding losses. The movement loss,
$\mathcal{L}_{\mathrm{move}}=\sum_{s\in\mathcal{A}}
\|\boldsymbol{\delta}_s\|_2^2$, favors minimal changes to the observed pose,
while the classification loss,
$\mathcal{L}_{\mathrm{cls}}=\operatorname{BCE}(p(\boldsymbol{\delta}),1)$,
drives the reconstructed pose toward \blue{a high estimated recognition probability}. Reachability violations are penalized by
$\mathcal{L}_{\mathrm{reach}}=\sum_{s\in\mathcal{A}}
[\operatorname{ReLU}(d_s-R_s^{\max})^2+
\operatorname{ReLU}(R_s^{\min}-d_s)^2]$, where $d_s$ is the
arm-root-to-target distance and $R_s^{\min}$ and $R_s^{\max}$ are the
permitted reach bounds. To discourage unnecessary across-torso motion, we use
$\mathcal{L}_{\mathrm{cross}}=\sum_{s\in\mathcal{A}}
\operatorname{ReLU}(c_s(\boldsymbol{\delta})-c_s(\mathbf{0})-m_x)^2$,
where $c_s$ measures crossing of the body midline and $m_x$
specifies allowed additional crossing. Defining this term relative to the
original configuration $c_s(\mathbf{0})$ avoids penalizing an existing
cross-body pose. Finally,
$\mathcal{L}_{\mathrm{forward}}=\sum_{s\in\mathcal{A}}
\operatorname{ReLU}(e_{\min}-e_s)^2$ encourages sufficient forward extension,
where $e_s$ is the hand's signed forward distance from the shoulder midpoint
and $e_{\min}$ is the minimum desired extension.

\noindent\textbf{Robustness and Perturbation Minimization.}
Poses that barely cross the RMHE decision boundary may be difficult for a user to match, because small deviations due to joint positioning errors could reverse the estimate. To reduce this, MindReadAR evaluates small positive and negative displacements along each optimized hand coordinate. Candidates are accepted only if they meet the required estimated recognition probability, and a proportion of their neighbors remain on the positive side of the boundary. MindReadAR then binary-searches toward the original pose to further reduce movement before passing the result to the Guidance Manager.

\vspace{-5pt}
\subsection{AR Guidance}
\label{sec:ar_guidance}
With robot perception estimated and a counterfactual pose generated when needed, \ProjectName creates AR FoV and Pose Guidance.

\noindent\textbf{FoV Guidance.}
\ProjectName assumes the robot camera's FoV parameters are known a priori and configured in the AR application. The Guidance Manager combines these parameters with the robot position and heading estimate to construct FoV guidance. For the fully spatial presentation, \ProjectName intersects the estimated FoV volume with the floor plane and renders the resulting footprint as a spatial yellow outline, as shown in Fig.~\ref{fig:teaser}(d). The footprint remains anchored to the estimated robot pose and updates as its tracked position and heading change, providing a spatial cue for where the user should position themselves to be visible. 

\noindent\textbf{Pose Guidance.}
\ProjectName uses the RMHE's \blue{estimated recognition probability} to determine whether the user's pose is likely to be understood. If not, the Counterfactual Pose Optimizer generates a counterfactual pose, which the Guidance Manager presents alongside user joint positions from the Body Joint Tracker. In the fully spatial presentation shown in Fig.~\ref{rmhe_diagram}(c) and Fig.~\ref{fig:teaser}(e), Pose Guidance renders two upper-body skeletons in front of the user: the Current Skeleton formed from the user's current joints and a Target Skeleton formed from the joints of the counterfactual pose, \blue{guiding the user on moving from their current to a target pose the robot is estimated to understand.} Current joints are shown in orange, and target joints in blue. As the user adjusts their pose, the current joints move in response; joints that satisfy their corresponding target constraints become matched joints and are shown in green (Fig.~\ref{fig:teaser}(e)), providing feedback on which parts of the counterfactual pose have been achieved. Once all joints are matched, a checkmark is displayed above the skeletons. Because the Target Skeleton is generated from the current pose, Pose Guidance asks users to minimally adapt an already familiar \blue{implicit communication behavior} rather than learn a new generic posture, \blue{reducing unnecessary movement and allowing robot constraints to be learned as a minor adjustment, supporting shared mental model alignment.}

\noindent\textbf{2D Guidance.}
MindReadAR also provides 2D variants of FoV and Pose Guidance, shown together in Fig.~\ref{rmhe_diagram}(b). For 2D Pose Guidance, two headset-fixed panels present the Current Skeleton and Target Skeleton from complementary isometric viewpoints. The same color semantics are retained as in the spatial presentation. For 2D FoV Guidance, a headset-fixed minimap represents the spatial relationship between the user and robot. The minimap shows the robot's estimated location, the user's position and orientation as an arrow, and the robot's estimated FoV as a yellow outline.

\section{User Study}
\label{sec:user_study}
To evaluate \ProjectName, we conducted a Duke University IRB-approved within-subjects study with 30 participants performing a hospital-inspired workflow involving object transfers, as in hospital HRC deployments~\cite{valner2022scalable, Li2026HospitalLogisticsRobots}. We formulate three research questions:
\begin{enumerate}[label={\textbf{RQ\arabic{enumi}:}}, leftmargin=2.5em]
\item How does \ProjectName guidance affect shared mental model alignment, reflected in users' ability to \blue{adapt so the robot can recognize their implicit communication and transfer intent?}
\item \blue{What benefits do FoV guidance and the addition of pose guidance provide for task performance and user experience?}
\item How do the benefits of 2D AR guidance compare with those of fully spatial AR guidance relative to no guidance?
\end{enumerate}

\subsection{Study Design}
\label{sec:study_design}

\begin{figure}[t]
\centering
\vspace{0.15cm}
\includegraphics[width=0.95\linewidth,trim={0 40pt 0 0},clip, alt={Three-panel photographic depiction of the hospital-inspired study environment. Panel (a) shows the overall room layout from the robot side of the workspace. A participant stands at a workstation centered against the far wall. A  specimen disposal bin is mounted to the participant's left and a medication disposal bin to the participant's right; zoomed-in versions are shown for clearer detail. The Unitree Go2 is positioned in the foreground. A dashed horizontal line marks the robot's fixed straight travel route across the room, and two angled lines extending from the robot illustrate the range of possible interaction orientations, from 30 degrees to 150 degrees. Panel (b) provides a closer view of the participant at the workstation while wearing the Quest headset and reading an order card. The unprocessed-item shelf containing bottles is directly in front of the participant, the order cards are to the right, and specimen and medication staging shelves are positioned on either side. Panel (c) shows an expedited-transfer interaction after transfer intent recognition: the participant bends toward the stopped Go2 and places a bottle into the robot's opened pickup container.}]{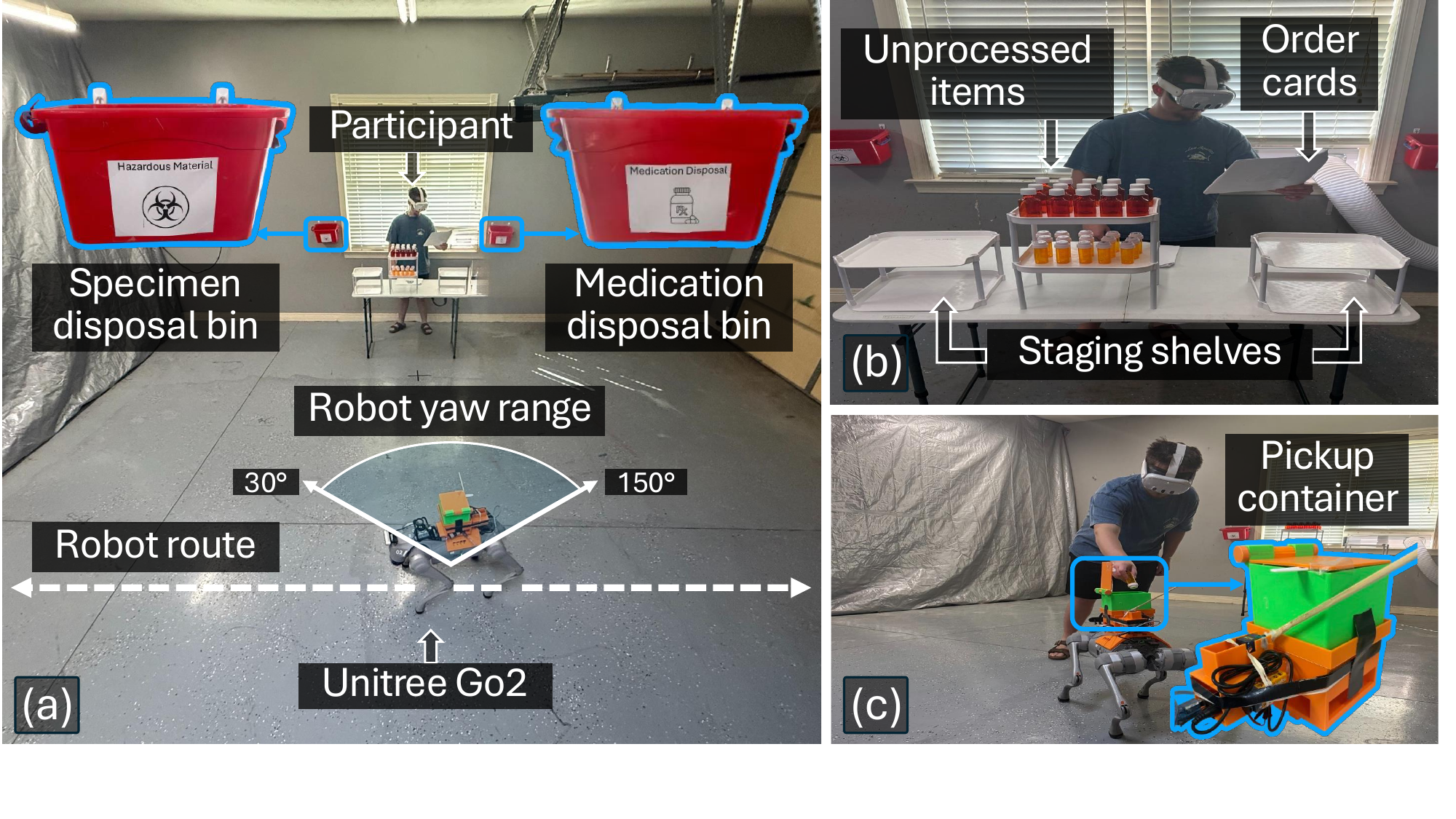}
\vspace{-0.35cm}
\caption{Study environment. (a) Room layout showing the participant workspace, Go2 route, and robot \(30^\circ\!-\!150^\circ\) interaction yaw. (b) Participant reads an order card at their workstation. (c) Participant \blue{transfers bottle to Go2 container} after \blue{their intent is recognized.}}
\vspace{-0.6cm}
\label{study_environment}
\Description{Three-panel photographic depiction of the hospital-inspired study environment. Panel (a) shows the overall room layout from the robot side of the workspace. A participant stands at a workstation centered against the far wall. A  specimen disposal bin is mounted to the participant's left and a medication disposal bin to the participant's right; zoomed-in versions are shown for clearer detail. The Unitree Go2 is positioned in the foreground. A dashed horizontal line marks the robot's fixed straight travel route across the room, and two angled lines extending from the robot illustrate the range of possible interaction orientations, from 30 degrees to 150 degrees. Panel (b) provides a closer view of the participant at the workstation while wearing the Quest headset and reading an order card. The unprocessed-item shelf containing bottles is directly in front of the participant, the order cards are to the right, and specimen and medication staging shelves are positioned on either side. Panel (c) shows an expedited-transfer interaction after transfer intent recognition: the participant bends toward the stopped Go2 and places a bottle into the robot's opened pickup container.}
\end{figure}

\noindent\textbf{Study Task.}
During the study, participants acted as hospital workers processing specimens and medications while the Go2 autonomously followed a recurring courier route. Each trial used 12 sequentially revealed order cards (Fig.~\ref{study_environment}(b)), each specifying an item type and one of three actions: exception, routine staging, or expedited robot transfer. Each trial included six specimen and six medication cards, with four cards for each of the three actions. For each card, participants retrieved a bottle of a specified type from the unprocessed-item shelf (Fig.~\ref{study_environment}(b)) and completed the indicated action before revealing the next card. Exception items were placed in disposal bins (Fig.~\ref{study_environment}(a)), routine items on staging shelves (Fig.~\ref{study_environment}(b)), and expedited items were transferred to the robot's container (Fig.~\ref{study_environment}(c)). These actions embedded \blue{object transfers} within a broader item-processing task, emulating the combination of local processing and robot-centric tasks found in hospital logistics workflows~\cite{CDC_CLIA_specimens,Li2026HospitalLogisticsRobots}. Sequential reveals prevented participants from batching expedited transfers, yielding four \blue{transfers} per trial. The staging and disposal tasks provided the surrounding workflow but did not affect robot behavior; only expedited transfer actions required robot interaction.

\noindent\textbf{Study Environment.}
The study was conducted in a $7.01 \times 6.78$~m room configured as a hospital workspace as seen in Fig.~\ref{study_environment}. Participants worked at a table with order cards, unprocessed items, and staging shelves, with disposal bins positioned behind them. The robot autonomously followed a fixed route using SLAM Toolbox and Nav2, stopping near the workstation on each pass. At each stop, the robot rotated to a randomly selected yaw between $30^\circ$ and $150^\circ$, so that users encountered it at different orientations during object transfers.

\noindent\textbf{\blue{Object Transfer Opportunities.}}
\blue{Transfers} were accepted only while the robot was stopped near the workstation. After rotating to its selected yaw, the \blue{robot's recognition model} became active for a 30~s window. \blue{Participants freely positioned themselves for transfers to avoid prescribing the behavior FoV guidance was intended to support.} \blue{Transfer intent was recognized by the robot when the recognition probability of its model exceeded 0.70 for two consecutive observations}; we set this requirement because false positives could unnecessarily initiate a transfer and disrupt the workflow in a real deployment. 
The robot carried a pickup container that remained closed until recognition (Fig.~\ref{study_environment}(c)), imitating hospital robots that transport items in secured compartments~\cite{Li2026HospitalLogisticsRobots}. Upon recognition, the container opened for 10~s for object placement, and then the robot resumed its route. If \blue{transfer intent} was not recognized within the window, the robot resumed the route without opening the container and the participant waited for the next opportunity.

\noindent\textbf{Experimental Conditions.}
\blue{Each participant completed four trials, one under each guidance condition: \emph{No guidance}, in which no AR content was presented; \emph{FoV only}, which provided spatial FoV guidance; \emph{2D guidance}, which provided both FoV and pose guidance through 2D visualizations; and \emph{FoV + Pose}, which provided both forms of spatial guidance. In the 2D guidance and FoV + Pose conditions, pose guidance appeared if participants remained within the estimated FoV for at least 3~s and the RMHE predicted their current pose would not be recognized. Although the activation delay helps avoid transient guidance, future work will incorporate context or activity recognition to better determine when guidance is appropriate. To mitigate participant fatigue, we omitted a Pose-only condition, prioritizing FoV-only guidance because visibility is a prerequisite for object transfer recognition. This design also addresses RQ1 and RQ3 while allowing RQ2 to assess the benefits of FoV guidance and the incremental effects of adding pose guidance.}

\noindent\textbf{Counterbalancing.}
Condition order was counterbalanced using a Williams balanced Latin square (8, 8, 7, and 7 participants per sequence). Four card sequences, balanced across item type and actions and with transfers distributed throughout, were independently counterbalanced. Each participant experienced each sequence once.

\vspace{-7pt}
\subsection{Participants and Study Procedure}
\label{sec:study_procedure}
\noindent\textbf{Participants.}
Our study included 30 participants (age: $M=39.20$, $SD=15.66$, range: 18--78 years): 19 female (63.3\%), 10 male (33.3\%), and one non-binary/third-gender (3.3\%). 14 participants (46.7\%) reported current or prior healthcare employment, including pharmacy technicians ($n=7$), pharmacists ($n=3$), a triage nurse, dental assistant, nursing professional, and CNA ($n=1$ each). None of the study participants contributed to the dataset described in Sec.~\ref{sec:handoff_dataset}.

\begin{figure}[t]
\centering
\vspace{0.15cm}
\includegraphics[width=0.9\linewidth, alt={Flow diagram showing identical shared-mental-model measurements conducted immediately before and after their first trial. The top row represents the pre-Trial-1 assessment. First, the participant independently chooses a position relative to the robot and a pose that they believe the robot will interpret correctly. The robot then captures synchronized RGB and depth images of that configuration. The captured observation is analyzed in two ways against the robot model. Perceptual alignment is represented by a body skeleton whose relevant keypoints are marked green when visible to the robot and red when not visible. Interpretive alignment is represented by a semicircular gauge showing the Object Transfer Recognition Model's predicted probability of an intended transfer from zero to one. The bottom row repeats the same sequence after the first trial: the participant again chooses a position and pose without feedback, the robot captures RGB and depth observations, and the same perceptual and interpretive metrics are calculated. The illustrative post-trial example shows more visible keypoints and a higher probability gauge than the illustrative pre-trial example.}]{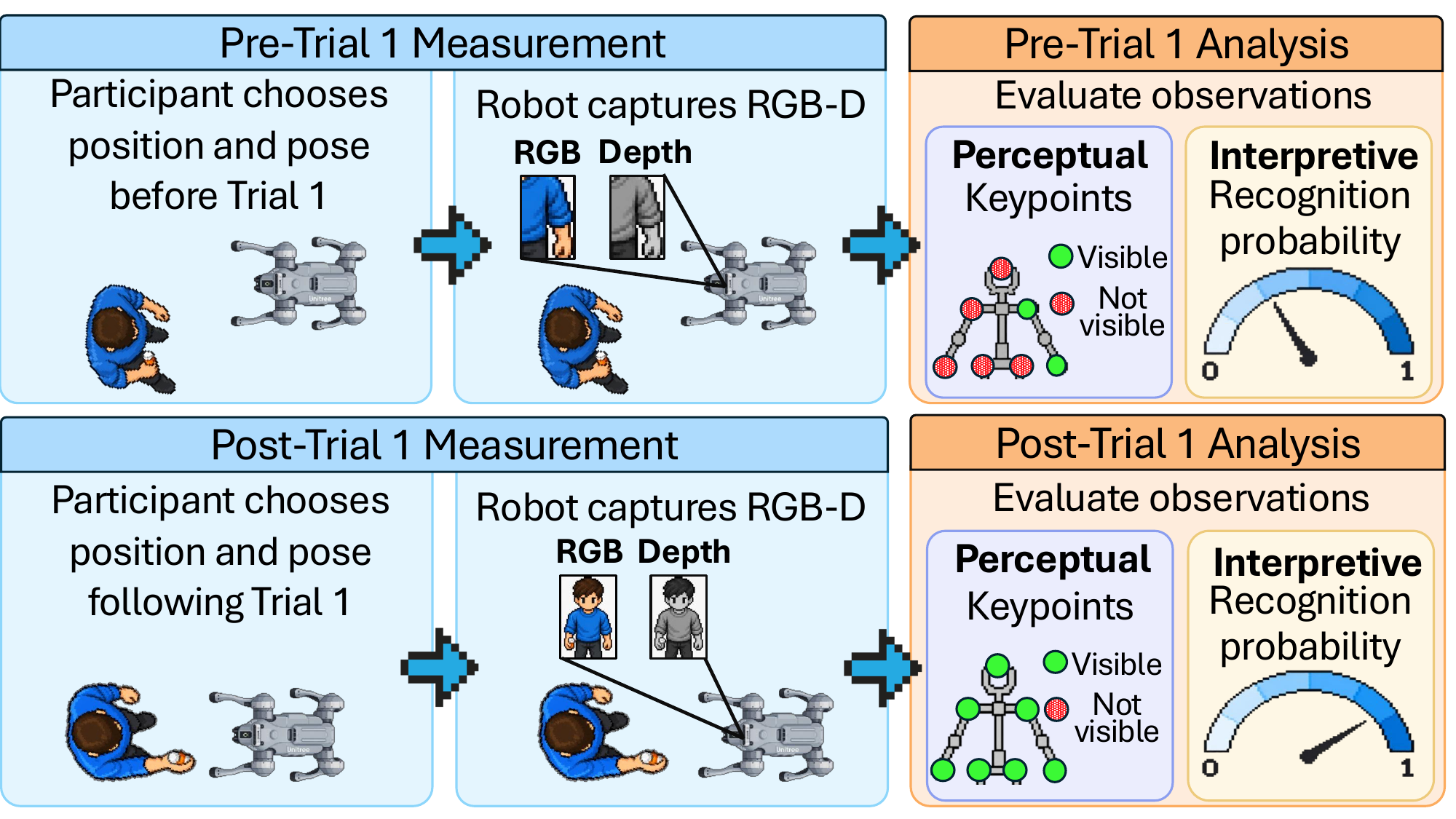}
\vspace{-0.2cm}
\caption{Shared mental model assessment. Participants selected a position and pose before and after their first trial; visible keypoints and \blue{robot recognition probability} served as alignment proxies.}
\vspace{-0.5cm}
\label{smm_alignment_process}
\Description{Flow diagram showing identical shared-mental-model measurements conducted immediately before and after their first trial. The top row represents the pre-Trial-1 assessment. First, the participant independently chooses a position relative to the robot and a pose that they believe the robot will interpret correctly. The robot then captures synchronized RGB and depth images of that configuration. The captured observation is analyzed in two ways against the robot model. Perceptual alignment is represented by a body skeleton whose relevant keypoints are marked green when visible to the robot and red when not visible. Interpretive alignment is represented by a semicircular gauge showing the Object Transfer Recognition Model's predicted probability of an intended transfer from zero to one. The bottom row repeats the same sequence after the first trial: the participant again chooses a position and pose without feedback, the robot captures RGB and depth observations, and the same perceptual and interpretive metrics are calculated. The illustrative post-trial example shows more visible keypoints and a higher probability gauge than the illustrative pre-trial example.}
\end{figure}

\noindent\textbf{Study Procedure.}
Upon arrival, participants signed a consent form, completed a demographic and experience survey, and reviewed instructions describing the task, robot, and guidance. Before interaction with the robot or guidance, participants completed a baseline shared mental model assessment, shown in Fig.~\ref{smm_alignment_process}. Holding a bottle from the study, they independently selected (1) a position where they believed the robot could perceive them and (2) a pose they believed the robot would interpret as showing \blue{implicit communication indicating intent to transfer.} No feedback from an experimenter nor the robot was provided, participants did not transfer the bottle, and the pickup container remained closed. Once ready, an experimenter captured \blue{robot RGB-D images and recorded the robot model's prediction and the participant's detected keypoints.}

Participants then completed all four experimental conditions in counterbalanced order using a different card sequence in each trial. After their first trial, they repeated the same shared mental model assessment, allowing us to measure changes in perceptual and interpretive alignment following initial exposure as described in Sec.~\ref{sec:study_data_collection}. Participants wore the Meta Quest 3 in every condition, including \emph{No guidance}, to control for effects of wearing the headset. Following each trial, they completed the NASA-TLX~\cite{NASATLX}, UMUX-Lite~\cite{UMUX-Lite}, and HRI fluency questionnaire~\cite{Paliga2021Fluency}.

\vspace{-9pt}
\subsection{Data Collection}
\label{sec:study_data_collection}
\noindent\textbf{Shared Mental Model Alignment.}
We assessed shared mental model alignment before and after participants' first trial, using the assessment described above. This isolated whether guidance produced a change in participants' understanding of the robot before repeated task experience accumulated but does not assume guidance is needed only once or alignment remains stable. Using the RGB-D observations collected during these assessments, we quantified two dimensions of alignment. \emph{Perceptual alignment} was measured as the fraction of seven relevant RTMPose body keypoints visible to the robot, while \emph{interpretive alignment} was measured using the \blue{robot model's recognition probability.} \blue{Alignment was thus compared between-subjects by first-trial condition.}

\noindent\textbf{Task Performance.}
We measured total trial completion time \blue{from when the participant entered a designated trigger area until they placed the final item specified by the last card} as an end-to-end measure of workflow efficiency.
The total time includes \blue{non-transfer processing, waiting for robot arrival, and delays from missed transfers,} because the study models an entire hospital workflow where missed transfer opportunities consequently delay the overall task.

\noindent\textbf{User Experience.}
Following each trial, participants completed the NASA-TLX~\cite{NASATLX}, UMUX-Lite~\cite{UMUX-Lite}, and the HRI fluency questionnaire~\cite{Paliga2021Fluency} to assess perceived workload, usability, and coordination. 

\section{Study Results}
\label{sec:results}
We report results by research question. Planned pairwise comparisons were evaluated irrespective of the omnibus test and Holm-corrected separately within the guidance-versus-No-guidance and guidance-versus-guidance families.

\subsection{RQ1: Shared Mental Model Alignment}
\begin{figure}[t]
\centering
\includegraphics[width=0.94\linewidth, alt={Two-panel statistical figure comparing shared mental model alignment across the four first-trial conditions: No guidance, FoV only, 2D guidance, and FoV + Pose. Different hatch patterns distinguish the conditions. Panel (a), Perceptual alignment, is a grouped bar chart of predicted post-trial perceptual alignment at three representative levels of pre-trial alignment: low, corresponding to 1.25 of 7 relevant keypoints visible; median, corresponding to 4 of 7; and high, corresponding to 6 of 7. At low initial alignment, the No-guidance bar is substantially lower than all three guidance bars. The same pattern remains at the median initial-alignment level, although the difference is smaller. At high initial alignment, the bars for all four conditions are closer together. Error bars accompany each estimate. Significance brackets indicate that each guidance condition is significantly higher than No guidance at the low and median baseline levels, while no significant guidance-versus-No-guidance differences are shown at the high baseline level. Panel (b), Interpretive alignment, shows box plots of baseline-adjusted post-trial robot recognition probability for the four first-trial conditions. The No-guidance distribution is concentrated near zero, whereas FoV only, 2D guidance, and FoV + Pose have substantially higher distributions. Significance brackets marked with one star connect No guidance to each of the three guidance conditions; no significant differences among the three guided conditions are indicated.}]{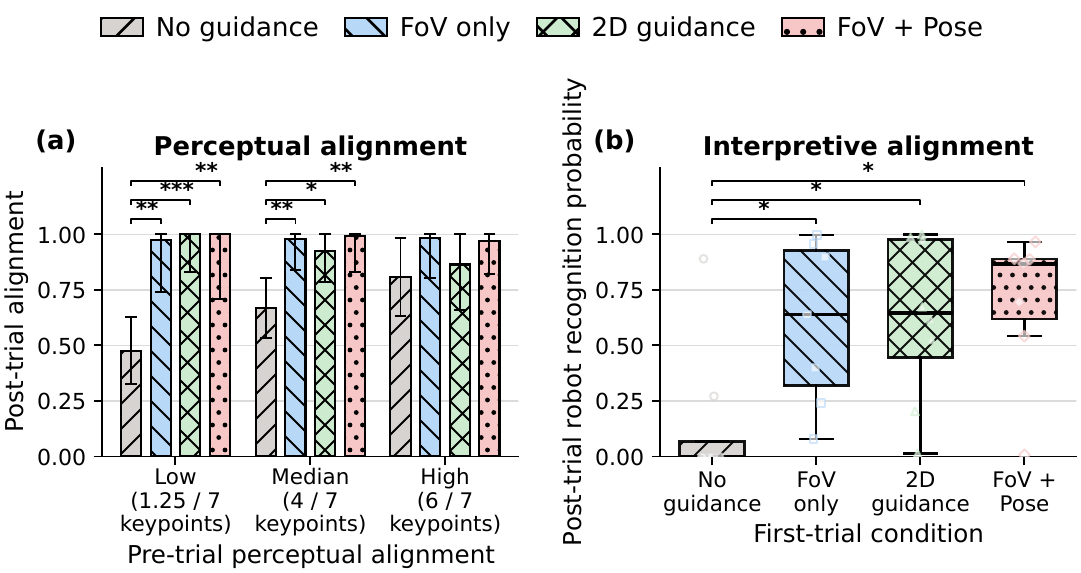}
\vspace{-0.4cm}
\caption{Shared mental model alignment outcomes. (a) Post-trial perceptual alignment at low, median, and high pre-trial alignment by first-trial condition. (b) Baseline-adjusted post-trial interpretive alignment by first-trial condition. * $p<.05$, ** $p<.01$, *** $p<.001$.}
\vspace{-0.35cm}
\label{fig:smm_alignment}
\Description{Two-panel statistical figure comparing shared mental model alignment across the four first-trial conditions: No guidance, FoV only, 2D guidance, and FoV + Pose. Different hatch patterns distinguish the conditions. Panel (a), Perceptual alignment, is a grouped bar chart of predicted post-trial perceptual alignment at three representative levels of pre-trial alignment: low, corresponding to 1.25 of 7 relevant keypoints visible; median, corresponding to 4 of 7; and high, corresponding to 6 of 7. At low initial alignment, the No-guidance bar is substantially lower than all three guidance bars. The same pattern remains at the median initial-alignment level, although the difference is smaller. At high initial alignment, the bars for all four conditions are closer together. Error bars accompany each estimate. Significance brackets indicate that each guidance condition is significantly higher than No guidance at the low and median baseline levels, while no significant guidance-versus-No-guidance differences are shown at the high baseline level. Panel (b), Interpretive alignment, shows box plots of baseline-adjusted post-trial robot recognition probability for the four first-trial conditions. The No-guidance distribution is concentrated near zero, whereas FoV only, 2D guidance, and FoV + Pose have substantially higher distributions. Significance brackets marked with one star connect No guidance to each of the three guidance conditions; no significant differences among the three guided conditions are indicated.}
\end{figure}

\noindent\textbf{Perceptual Alignment.}
Controlling for pre-trial alignment, an additive ANCOVA showed a significant first-condition effect (\(F(3,25)=5.223\), \(p=.006\), \(\eta_p^2=.385\)), but a follow-up interaction model showed a significant pre-alignment × condition interaction (\(F(3,22)=3.576\), \(p=.030\)). We therefore examined condition differences at representative baseline levels. Participants with low or moderate pre-trial alignment showed higher post-trial alignment with guidance than without, whereas no significant differences were observed for those with high pre-trial alignment (Fig.~\ref{fig:smm_alignment}(a)).

At the 25th percentile of pre-trial alignment, post-trial alignment was significantly higher than under No guidance following FoV only ($\Delta=.500$, $p_{\mathrm{Holm}}=.003$), 2D guidance ($\Delta=.531$, $p_{\mathrm{Holm}}<.001$), and FoV + Pose ($\Delta=.543$, $p_{\mathrm{Holm}}=.003$). The same pattern was observed at the median level, where all guidance conditions produced higher alignment than No guidance ($\Delta=.255$--$.322$, all $p_{\mathrm{Holm}}\leq.011$). At the 75th percentile of pre-trial alignment, none of the guidance conditions differed significantly from No guidance (all $p_{\mathrm{Holm}}\geq.480$).  Consistent with this, pre-trial alignment predicted post-trial alignment under No guidance ($b=.491$, 95\% CI $[.206,.777]$, $p=.002$), but not under any guidance condition (all $p\geq.300$).

\noindent\textbf{Interpretive Alignment.}
The pre-alignment $\times$ condition interaction was not significant ($p=.587$), so we used a common-slope ANCOVA. Controlling for pre-trial robot recognition probability, first-trial condition significantly affected post-trial robot recognition probability ($F(3,25)=3.581$, $p=.028$, $\eta_p^2=.301$). All three guidance conditions produced higher adjusted post-trial probabilities than No guidance ($\Delta=.470$--$.570$, all $p_{\mathrm{Holm}}\leq.026$; Fig.~\ref{fig:smm_alignment}(b)).


\subsection{RQ2: Task Performance and UX}
\subsubsection{Task Performance}
\begin{figure}[t]
\centering
\includegraphics[width=.94\linewidth, alt={Two-panel boxplot figure comparing the four guidance conditions. Panel (a) shows total trial completion time, with No guidance having the highest median and FoV + Pose the lowest; a significance bracket indicates that FoV + Pose was significantly faster than No guidance. Panel (b) shows Raw NASA-TLX workload scores from 0 to 20, with all three guidance conditions having lower workload than No guidance; significance brackets indicate differences between No guidance and FoV only, 2D guidance, and FoV + Pose. Individual participant observations are overlaid on each boxplot, and conditions are distinguished by color and hatch pattern.}]{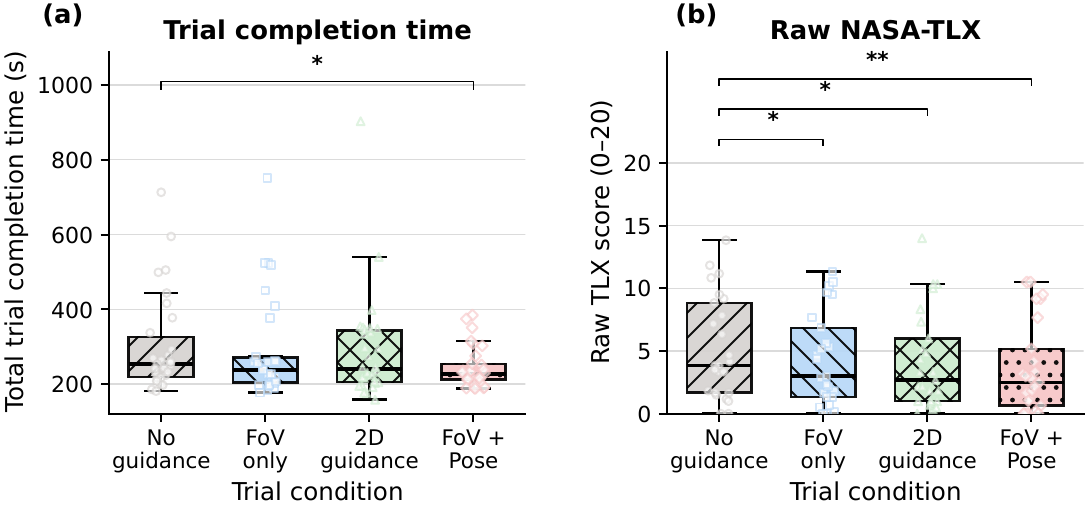}
\vspace{-0.5cm}
\caption{Completion time and TLX results. (a) Trial completion time by guidance condition. (b) Raw NASA-TLX workload by guidance condition. * $p<.05$, ** $p<.01$, *** $p<.001$.}
\vspace{-0.5cm}
\label{fig:task_performance}
\Description{Two-panel boxplot figure comparing the four guidance conditions. Panel (a) shows total trial completion time, with No guidance having the highest median and FoV + Pose the lowest; a significance bracket indicates that FoV + Pose was significantly faster than No guidance. Panel (b) shows Raw NASA-TLX workload scores from 0 to 20, with all three guidance conditions having lower workload than No guidance; significance brackets indicate differences between No guidance and FoV only, 2D guidance, and FoV + Pose. Individual participant observations are overlaid on each boxplot, and conditions are distinguished by color and hatch pattern.}
\end{figure}

\noindent\textbf{Trial Completion Time.}
For task performance, FoV + Pose trials had 19.4\% shorter completion times than No guidance trials ($t(29)=-2.720$, $p_{\mathrm{Holm}}=.033$, $d_z=-.497$), whereas FoV only and 2D guidance did not differ significantly from No guidance (both $p_{\mathrm{Holm}}=1.000$). No guided conditions differed significantly from one another (all $p_{\mathrm{Holm}}\geq.091$; Fig.~\ref{fig:task_performance}(a)). The overall condition effect was not significant in the Greenhouse--Geisser-corrected ANOVA ($F(2.241,64.979)=1.761$, $p=.176$, $\eta_p^2=.057$).


\noindent\textbf{Trial Position Effects.}
A mixed-effects completion-time model including condition, trial position, card order, and a participant random intercept found no significant condition effect ($\chi^2(3)=7.172$, $p=.067$), a trial-position effect ($\chi^2(3)=40.548$, $p<.001$), no significant card-order effect ($\chi^2(3)=5.908$, $p=.116$), and a condition $\times$ trial-position interaction ($\chi^2(9)=19.648$, $p=.020$). Adjusted completion time decreased from 371.6~s (Trial 1) to 238.2~s (Trial 4); preceding condition did not significantly predict completion time in Trials 2--4 ($p=.222$).


\subsubsection{User Experience}
\noindent\textbf{Workload.} NASA-TLX workload was analyzed using the unweighted Raw TLX composite, with Performance reverse-scored because higher scores indicated better perceived performance. \blue{Complete data were only available for 25 participants due to an error with survey software.} Raw TLX differed by condition ($F(3,72)=5.460$, $p=.002$, $\eta_p^2=.185$; Fig.~8(b)), with lower workload under all guidance conditions than No guidance (all $p_{\mathrm{Holm}}\le .044$, $|d_z|=.461\text{--}.730$) and no significant differences among guided conditions (all $p_{\mathrm{Holm}}\ge .189$). Mental Demand, Performance, and Effort showed omnibus effects (all $p\le .025$); Effort was lower under all guidance conditions than No guidance (all $p_{\mathrm{Holm}}\le .025$).

\noindent\textbf{Usability and HRI Fluency.}
\blue{Neither usability ($\chi^2(3)=3.874$, $p=.275$, Kendall's $W=.043$) nor fluency ($\chi^2(3)=4.448$, $p=.217$, $W=.049$) showed omnibus effects, although FoV + Pose improved fluency relative to No guidance ($p_{\mathrm{Holm}}=.039$, $r=.647$).}

\subsection{RQ3: 2D versus Fully Spatial 3D Guidance}
Both 2D guidance and FoV + Pose improved interpretive alignment, improved perceptual alignment for participants with low or median baseline alignment, and reduced workload relative to No guidance. FoV + Pose also reduced task completion time by 19.4\% relative to No guidance ($p_{\mathrm{Holm}}=.033$), whereas 2D guidance did not; however, the two guided formats did not differ significantly from one another ($p_{\mathrm{Holm}}=.167$). Neither format differed from No guidance in usability, while HRI fluency was higher only following FoV + Pose.

\vspace{-0.25cm}
\section{Discussion}\label{sec:discussion}
Our results show that \ProjectName improved shared mental model alignment (RQ1), with guidance reducing workload and FoV + Pose guidance also reducing task completion time (RQ2), while 2D guidance retained the alignment and workload benefits (RQ3).

\noindent\textbf{Guidance Supports Alignment and Outcomes.}
\ProjectName changed how participants understood and \blue{implicitly communicated with the robot}. Perceptual guidance benefited initially less-aligned participants most, while highly aligned participants showed little additional benefit. Interpretive alignment also improved, with all guidance conditions producing higher post-trial recognition probabilities than No guidance after controlling for baseline. Importantly, these effects persisted when participants selected their position and pose \emph{without guidance}, supporting an interpretation of improved shared mental model alignment rather than only improved behavior while guidance was present. FoV-only guidance may have improved interpretive alignment by offloading perceptual reasoning, allowing users to focus on learning poses the robot would recognize.

Alignment improvements were accompanied by reduced workload, while FoV + Pose significantly reduced completion time relative to No guidance, with no observed decreases in usability or fluency. Task performance results must nevertheless be interpreted alongside the trial-position effect. Counterbalancing reduces the likelihood that learning alone explains condition differences; however, the condition $\times$ trial-position interaction indicates that guidance effects varied with experience. Shared mental model alignment, however, was measured before learning could accumulate across trials, so accumulated learning cannot explain the observed alignment differences. \blue{Completion times were also influenced by robot route timing, and the nonsignificant omnibus warrants caution.}

\noindent\textbf{Implications for AR Guidance.}
Our mental model alignment results suggest two complementary roles for AR guidance. First, guidance could calibrate users' understanding of robot perceptual constraints, as initially less-aligned participants benefited most. Second, guidance could address emerging mismatches between user expectations and robot capabilities. Participants' improved unguided poses following guided exposure suggest that guidance can recalibrate understanding beyond the moment of use. Future systems could therefore introduce guidance when misalignment occurs and withdraw it once successful interaction resumes.

Both 2D guidance and FoV + Pose improved alignment and reduced workload, suggesting guidance may also be effective in a format compatible with smartglasses. \blue{This may be particularly valuable in hospitals, where the weight and perceptual limitations of headsets may make use impractical~\cite{javaheri2025assessing}.} Benefits for efficiency were less clear, as only FoV + Pose significantly reduced completion time, but the two formats did not differ significantly from one another. The results therefore do not establish a definite efficiency advantage for spatial guidance. \blue{More broadly, these benefits were achieved using headset-side estimates only, suggesting potential for generating guidance in scenarios with limited robot communication.}

\noindent\textbf{\blue{Applicability and Alternative Interaction Mechanisms.}}
\blue{While explicit communication through buttons or speech may sometimes simplify interaction, implicit communication may often be preferable. For example, underwater human--robot collaboration~\cite{birk2022survey}, military deployments~\cite{paul2023survey}, and disaster response~\cite{dewangan2024realtime} may favor body movements when speech or robot access is difficult or undesirable. Runtime communication may also be limited in these cases, making epistemically informed guidance valuable. Implicit communication may also provide benefits in noisy environments when speech recognition may be unreliable. Prior work has also identified concerns about discomfort when speaking to agents in shared environments~\cite{kim2026speechless,robot2025speaking,kowalczuk2024impact}, suggesting a potential preference for alternatives even when speech is feasible. Implicit communication may also reduce explicit coordination during tasks such as assembly, where a user can present a component to a robot while implicitly signaling readiness for assistance. While simpler guidance methods, such as static instructions or generic pose templates, may sometimes suffice~\cite{DIS_21_CameraReady_Posture_Guidance,cavalcanti2019usability}, \ProjectName tailors guidance to the user's current behavior, encouraging minimal adjustments. Overall, our approach complements, rather than demonstrates superiority over, these alternatives, explicit communication, and robot improvements.}

\noindent\textbf{Limitations and Future Work.}
Several limitations qualify our findings. Our study used one robot in a controlled setting; \blue{in future work, we will investigate if the observed benefits generalize to more robots and to clinical workflows.} \blue{Our study also prevents isolating the effects of pose guidance alone.} Shared mental model alignment was measured around participants' first exposure, but not whether alignment developed over longer periods; in future work, we will apply repeated measurements to address this. \blue{Additionally, our alignment measures serve as proxies for shared mental models.}

\blue{Adapting \ProjectName to new robots would also require setting new camera parameters and adapting the orientation estimator. The RMHE would also require retraining. In future work, we will investigate learning from visible robot responses as a source of supervision.} \blue{More broadly, we plan to investigate supporting implicit communication and shared mental models with AR guidance in scenarios beyond object transfers, during complex interactions with diverse implicit signaling, such as helping users communicate navigational intent or target objects in shared workspaces.}

\vspace{-9pt}
\section{Conclusion}
\label{sec:conclusion}
This paper presents \ProjectName, an AR-HRC system that uses epistemic reasoning to estimate a robot's perceptual and interpretive constraints and translate them into AR guidance \blue{for enhancing shared mental models through human adaptation}, without runtime robot--headset communication. In our 30-participant hospital-inspired study, guidance improved shared mental model alignment and reduced workload; spatial FoV and Pose Guidance also reduced task completion time by 19.4\%, while 2D guidance retained the alignment and workload benefits. These findings show how epistemically informed AR guidance can support shared mental models during HRC.


\begin{acks}
We thank all participants for their contributions and the Duke Cyber-Physical Systems Lab for its support with this work. This work was supported in part by NSF grants CSR-2312760, CNS-2112562, CNS-2625580, IIS-2231975, and IIS-2616182, NSF Award 2616134, NSF CAREER Award IIS-2046072, NSF NAIAD Award 2332744, a Cisco Research Award, a Meta Research Award, Defense Advanced Research Projects Agency Young Faculty Awards HR0011-24-1-0001 and D25AC00371, and the Army Research Laboratory under Cooperative Agreement Number W911NF-23-2-0224. The views and conclusions contained in this document are those of the authors and should not be interpreted as representing the official policies, either expressed or implied, of the Defense Advanced Research Projects Agency, the Army Research Laboratory, or the U.S. Government. This paper has been approved for public release; distribution is unlimited. No official endorsement should be inferred. The U.S. Government is authorized to reproduce and distribute reprints for Government purposes notwithstanding any copyright notation herein.
\end{acks}


\balance
\bibliographystyle{ACM-Reference-Format}
\bibliography{ref}

@String{Computing = "Computing" }

@String{Computer = "{IEEE} Computer" }

@String{Chelsea = "Chelsea" }

@String{Springer = "Springer-Verlag" }

@inproceedings{HRI_2023_Robot_SafetyZones_AR,
author = {Cogurcu, Yunus Emre and Maddock, Steve},
title = {Augmented Reality Safety Zone Configurations in Human-Robot Collaboration: A User Study},
year = {2023},
booktitle = {Companion of the 2023 ACM/IEEE International Conference on Human-Robot Interaction}
}

@inproceedings{ROMAN_2022_Virtual_Barriers,
  author    = {Hoang, Khoa C. and Chan, Wesley P. and Lay, Steven
               and Cosgun, Akansel and Croft, Elizabeth A.},
  title     = {Virtual Barriers in Augmented Reality for Safe and
               Effective Human-Robot Cooperation in Manufacturing},
  booktitle = {2022 31st IEEE International Conference on Robot
               and Human Interactive Communication (RO-MAN)},
  year      = {2022},
  publisher = {IEEE}
}

@INPROCEEDINGS{ISMAR_23_Convey_Robot_State_Intent,
  author={Owaki, Koichi and Techasarntikul, Nattaon and Shimonishi, Hideyuki},
  booktitle = { {P}roc. {I}{E}{E}{E} {I}{S}{M}{A}{R} }, 
  title = { {H}uman {B}ehavior {A}nalysis in {H}uman-{R}obot {C}ooperation with {A}{R} {G}lasses }, 
  year={2023}}

@INPROCEEDINGS{ICRA_2022_Convey_Arm_Intent,
  author={Macciò, Simone and Carfì, Alessandro and Mastrogiovanni, Fulvio},
  booktitle = { {P}roc. {I}{E}{E}{E} {I}{C}{R}{A} }, 
  title = { {M}ixed {R}eality as {C}ommunication {M}edium for {H}uman-{R}obot {C}ollaboration }, 
  year={2022}}

@inproceedings{UIST_2024_AR_Robot_Training,
  author = {Wang, Jun and Chang, Chun-Cheng and Duan, Jiafei and Fox, Dieter and Krishna, Ranjay},
  title = {EVE: Enabling Anyone to Train Robots using Augmented Reality},
  year = {2024},
  booktitle = {Proc. ACM UIST},
  articleno = {34},
}

@incollection{NASATLX,
title = {Development of NASA-TLX (Task Load Index): Results of Empirical and Theoretical Research},
publisher = {North-Holland},
year = {1988},
booktitle = {Human Mental Workload},
author = {Sandra G. Hart and Lowell E. Staveland}
}

@inproceedings{UMUX-Lite,
author = {Lewis, James R. and Utesch, Brian S. and Maher, Deborah E.},
title = {UMUX-LITE: when there's no time for the SUS},
year = {2013},
booktitle = {Proc. ACM CHI}
}

@ArtifactSoftware{R,
    title = {R: A Language and Environment for Statistical Computing},
    author = {{R Core Team}},
    organization = {R Foundation for Statistical Computing},
    address = {Vienna, Austria},
    year = {2019},
    url = {https://www.R-project.org/},
}

@INPROCEEDINGS{Pei_VRW_24_ARHRC_Ergonomics,
  author={Pei, Yunqiang and Jiang, Bowen and Zhang, Kaiyue and Lu, Ziyang and Zha, Mingfeng and Wang, Guoqing and Liu, Zhitao and Xie, Ning and Yang, Yang and Shen, Hengtao},
  booktitle={Proc. IEEE VRW}, 
  title={Toward Optimized AR-Based Human-Robot Interaction Ergonomics: Modeling and Predicting Interaction Comfort}, 
  year={2024}
  }

@INPROCEEDINGS{Choi_VRW_22_XR_Safe_HRC,
  author={Choi, Sung Ho and Park, Kyeong-Beom and Roh, Dong Hyeon and Lee, Jae Yeol and Ghasemi, Yalda and Jeong, Heejin},
  booktitle={Proc. IEEE VRW}, 
  title={An XR-based Approach to Safe Human-Robot Collaboration}, 
  year={2022}
  }

@INPROCEEDINGS{trust,
  author={Newbury, Rhys and Cosgun, Akansel and Crowley-Davis, Tysha and Chan, Wesley P. and Drummond, Tom and Croft, Elizabeth A.},
  booktitle = { {P}roc. {I}{E}{E}{E} {R}{O}-{M}{A}{N} }, 
  title = { {V}isualizing {R}obot {I}ntent for {O}bject {H}andovers with {A}ugmented {R}eality }, 
  year={2022}}

@INPROCEEDINGS{roboticassembly,
  author={Lunding, Rasmus S. and Lystbæk, Mathias N. and Feuchtner, Tiare and Grønbæk, Kaj},
  booktitle = { {P}roc. {I}{E}{E}{E} {I}{S}{M}{A}{R} }, 
  title = { {A}{R}-supported {H}uman-{R}obot {C}ollaboration: {F}acilitating {W}orkspace {A}wareness and {P}arallelized {A}ssembly {T}asks }, 
  year={2023}}

@misc{fastapi,
  author = {Ram{\'i}rez, Sebasti{\'a}n},
  title  = {{FastAPI}},
  url    = {https://fastapi.tiangolo.com}
}

@inproceedings{HRI_2018_Teleop_Indoors_Analytics_Comparison,
author = {Hedayati, Hooman and Walker, Michael and Szafir, Daniel},
title = {Improving Collocated Robot Teleoperation with Augmented Reality},
year = {2018},
booktitle = {Proc. ACM HRI},
}

@misc{CLIP,
      title={Learning Transferable Visual Models From Natural Language Supervision}, 
      author={Alec Radford and Jong Wook Kim and Chris Hallacy and Aditya Ramesh and Gabriel Goh and Sandhini Agarwal and Girish Sastry and Amanda Askell and Pamela Mishkin and Jack Clark and Gretchen Krueger and Ilya Sutskever},
      year={2021},
      archivePrefix={arXiv}
}

@article{slam_toolbox, year = {2021}, author = {Macenski, Steve and Jambrecic, Ivona}, title = {SLAM Toolbox: SLAM for the Dynamic World}, journal = {Journal of Open Source Software} }

@InProceedings{nav2,
author = {Macenski, Steven and Martin, Francisco and White, Ruffin and Ginés Clavero, Jonatan},
title = {The Marathon 2: A Navigation System},
booktitle = {Proc. IEEE IROS},
year = {2020}
}

@article{fronk2026artoo,
  author = {Christian Fronk and Hanting Ye and Zhehan Qu and Maria Gorlatova},
  title = {{ARTOO-DARTU}: Studying {AR-HRC} With {AR} Obstruction Mitigation During a Warehouse Task},
  journal = {Proceedings of the ACM on Human-Computer Interaction},
  articleno = {MHCI7668},
  year = {2026},
  month = aug,
  publisher = {Association for Computing Machinery},
  doi = {10.1145/3821671},
}

@article{chinchali2021network,
  title = {Network Offloading Policies for Cloud Robotics: A Learning-Based Approach},
  author = {Chinchali, Sandeep and Sharma, Apoorva and Harrison, James and Elhafsi, Amine and Kang, Daniel and Pergament, Evgenya and Cidon, Eyal and Katti, Sachin and Pavone, Marco},
  journal = {Autonomous Robots},
  year = {2021},
}

@inproceedings{dixit2025perceive,
  title = {Perceive With Confidence: Statistical Safety Assurances for Navigation with Learning-Based Perception},
  author = {Dixit, Anushri and Mei, Zhiting and Booker, Meghan and Storey-Matsutani, Mariko and Ren, Allen Z. and Majumdar, Anirudha},
  booktitle = {Proceedings of the 8th Conference on Robot Learning},
  year = {2025},
}

@article{IJSR_26_Indicate_Robot_Vision_With_AR,
  author    = {Wang, Hong and Phatak, Ridhima and Ocampo, James
               and Han, Zhao},
  title     = {Indicating Robot Vision Capabilities with
               Augmented Reality},
  journal   = {International Journal of Social Robotics},
  year      = {2026}
}

@inproceedings{HRI_26_Communicate_Robot_Ability_with_AR_Affordances,
  author = {Wang, Lauren W. and Kari, Mohamed and Abtahi, Parastoo},
  title = {Explainable OOHRI: Communicating Robot Capabilities and Limitations as Augmented Reality Affordances},
  year = {2026},
  booktitle = {Proc. ACM HRI},
}

@article{mathieu2000influence,
  author  = {Mathieu, John E. and Heffner, Tonia S. and Goodwin, Gerald F. and Salas, Eduardo and Cannon-Bowers, Janis A.},
  title   = {The Influence of Shared Mental Models on Team Process and Performance},
  journal = {Journal of Applied Psychology},
  year    = {2000}
}

@inproceedings{knepper2017implicit,
  author    = {Knepper, Ross A. and Mavrogiannis, Christoforos I. and Proft, Julia and Liang, Claire},
  title     = {Implicit Communication in a Joint Action},
  booktitle = {Proc. ACM HRI},
  year      = {2017}
}

@article{valner2022scalable,
  author  = {Valner, Robert and Masnavi, Houman and Rybalskii, Igor and P{\~o}llu{\"a}{\"a}r, Rauno and K{\~o}iv, Erik and Aabloo, Alvo and Kruusam{\"a}e, Karl and Singh, Arun Kumar},
  title   = {Scalable and Heterogenous Mobile Robot Fleet-Based Task Automation in Crowded Hospital Environments---A Field Test},
  journal = {Frontiers in Robotics and AI},
  year    = {2022}
}

@article{pan2017automated,
  author  = {Pan, Matthew K. X. J. and Skjerv{\o}y, Vidar and Chan, Wesley P. and Inaba, Masayuki and Croft, Elizabeth A.},
  title   = {Automated Detection of Handovers Using Kinematic Features},
  journal = {The International Journal of Robotics Research},
  year    = {2017}
}

@misc{kwan2020gesture,
  author        = {Kwan, Jun and Tan, Chinkye and Cosgun, Akansel},
  title         = {Gesture Recognition for Initiating Human-to-Robot Handovers},
  year          = {2020},
  eprint        = {2007.09945},
  archivePrefix = {arXiv},
  primaryClass  = {cs.RO},
  doi           = {10.48550/arXiv.2007.09945}
}

@inproceedings{ruiz2018finegrained,
  title     = {Fine-Grained Head Pose Estimation Without Keypoints},
  author    = {Ruiz, Nataniel and Chong, Eunji and Rehg, James M.},
  booktitle = {Proc. IEEE CVPRW},
  year      = {2018}
}

@article{khanna2026early,
  author  = {Khanna, Parag and Rajabi, Nona and Demir Kanik, Sumeyra U. and Kragic, Danica and Bj{\"o}rkman, M{\aa}rten and Smith, Christian},
  title   = {Early Detection of Human Handover Intentions in Human--Robot Collaboration: Comparing EEG, Gaze, and Hand Motion},
  journal = {Robotics and Autonomous Systems},
  year    = {2026}
}

@inproceedings{zhang2023flexible,
  author    = {Zhang, Gu and Fang, Hao-Shu and Fang, Hongjie and Lu, Cewu},
  title     = {Flexible Handover with Real-Time Robust Dynamic Grasp Trajectory Generation},
  booktitle = {Proc. IEEE IROS},
  year      = {2023}
}

@inproceedings{wang2024genh2r,
  author    = {Wang, Zifan and Chen, Junyu and Chen, Ziqing
               and Xie, Pengwei and Chen, Rui and Yi, Li},
  title     = {{GenH2R}: Learning Generalizable Human-to-Robot
               Handover via Scalable Simulation, Demonstration,
               and Imitation},
  booktitle = {Proc. IEEE CVPR},
  year      = {2024}
}

@article{pang2025stereo,
  author  = {Pang, Yik Lung and Xompero, Alessio and Oh, Changjae and Cavallaro, Andrea},
  title   = {Stereo Hand-Object Reconstruction for Human-to-Robot Handover},
  journal = {IEEE Robotics and Automation Letters},
  year    = {2025}
}

@techreport{hhs2023hicp,
  author      = {{HHS 405(d) Task Group}},
  title       = {Health Industry Cybersecurity Practices: Managing Threats and Protecting Patients: Technical Volume 2---Cybersecurity Practices for Medium and Large Healthcare Organizations},
  institution = {U.S. Department of Health and Human Services},
  year        = {2023},
  month       = apr
}

@techreport{rose2020zero,
  author      = {Rose, Scott and Borchert, Oliver and Mitchell, Stu and Connelly, Sean},
  title       = {Zero Trust Architecture},
  institution = {National Institute of Standards and Technology},
  type        = {NIST Special Publication},
  number      = {800-207},
  year        = {2020},
  doi         = {10.6028/NIST.SP.800-207}
}

@inproceedings{brooks2019building,
  author    = {Brooks, Connor and Szafir, Daniel},
  title     = {Building Second-Order Mental Models for Human-Robot Interaction},
  booktitle = {AAAI Fall Symposium Series: Artificial Intelligence for Human-Robot Interaction},
  year      = {2019},
  address   = {Washington, DC},
  eprint    = {1909.06508},
  archivePrefix = {arXiv}
}

@article{tabrez2020survey,
  author  = {Tabrez, Aaquib and Luebbers, Matthew B. and Hayes, Bradley},
  title   = {A Survey of Mental Modeling Techniques in Human--Robot Teaming},
  journal = {Current Robotics Reports},
  year    = {2020}
}

@article{IRAL_26_Virtual_Model_Control_Handoffs_with_AR,
  author = {Faris, Omar and Tadeja, Sławomir K. and Forni, Fulvio},
  journal = {IEEE Robotics and Automation Letters},
  title = {A Virtual Mechanical Interaction Layer Enables Resilient Human-to-Robot Object Handovers},
  year = {2026},
}

@inproceedings{HRI_24_WorkspaceOptToImproveHumanPred,
  author = {Tung, Yi-Shiuan and Luebbers, Matthew B. and Roncone, Alessandro and Hayes, Bradley},
  title = {Workspace Optimization Techniques to Improve Prediction of Human Motion During Human-Robot Collaboration},
  booktitle = {Proc. ACM HRI},
  year = {2024},
}

@inproceedings{Luebbers2024MentalModelAR,
  author = {Luebbers, Matthew B. and Hayes, Bradley},
  title = {Explainable Guidance and Justification for Mental Model Alignment in Human-Robot Teams},
  booktitle = {Companion Proc. ACM HRI},
  year = {2024},
}

@article{Chan2025AREyeGaze,
  author = {Chan, Wesley P. and Crouch, Morgan and Hoang, Khoa and Chen, Charlie and Robinson, Nicole and Croft, Elizabeth},
  title = {Improving Human-Robot Collaboration through Augmented Reality and Eye Gaze},
  journal = {ACM THRI},
  year = {2025},
}

@inproceedings{HRI_26_AR_Feedback_for_Robot_Teaching,
  author = {Moorman, Nina Marie and Luebbers, Matthew and Xi-Jia, Zhang and Lau, Yee Ching (Marcus) and Yao, Yixing and Langwasser, Megan and Zaidi, Zulfiqar and Chen, Letian and van Waveren, Sanne and Gombolay, Matthew},
  title = {Teaching the Teacher: Live Foundation Model and Augmented Reality Feedback for Human-to-Robot Skill Transfer},
  year = {2026},
  booktitle = {Proc. ACM HRI},
}

@inproceedings{SUI_24_TAGGAR,
  author = {Stover, Daniel and Bowman, Doug A.},
  title = {TAGGAR: General-Purpose Task Guidance from Natural Language in Augmented Reality using Vision-Language Models},
  booktitle = {Proc. ACM SUI},
  year = {2024},
}

@inproceedings{ISMAR_24_XaiR,
  author = {Srinidhi, Sruti and Lu, Edward and Rowe, Anthony},
  title = {XaiR: An XR Platform that Integrates Large Language Models with the Physical World},
  booktitle = {Proc. IEEE ISMAR},
  year = {2024},
}

@inproceedings{UIST_25_Guided_Reality,
  author    = {Zhao, Ada Yi and Gunturu, Aditya
               and Do, Ellen Yi-Luen and Suzuki, Ryo},
  title     = {Guided Reality: Generating Visually-Enriched
               {AR} Task Guidance with {LLMs} and Vision Models},
  booktitle = {Proc. ACM UIST},
  year      = {2025}
}

@inproceedings{DIS_21_CameraReady_Posture_Guidance,
  author = {Elsayed, Hesham and Hoffmann, Philipp and G{\"u}nther, Sebastian and Schmitz, Martin and Weigel, Martin and M{\"u}hlh{\"a}user, Max and M{\"u}ller, Florian},
  title = {CameraReady: Assessing the Influence of Display Types and Visualizations on Posture Guidance},
  booktitle = {Proc. ACM DIS},
  year = {2021},
}

@inproceedings{CHI_21_Situated_AR_Basketball,
  author = {Lin, Tica and Singh, Rishi and Yang, Yalong and Nobre, Carolina and Beyer, Johanna and Smith, Maurice A. and Pfister, Hanspeter},
  title = {Towards an Understanding of Situated AR Visualization for Basketball Free-Throw Training},
  booktitle = {Proc. ACM CHI},
  year = {2021},
}

@inproceedings{CHI_23_FlowAR_Yoga,
  author = {Jo, Hye-Young and Seidel, Laurenz and Pahud, Michel and Sinclair, Mike and Bianchi, Andrea},
  title = {FlowAR: How Different Augmented Reality Visualizations of Online Fitness Videos Support Flow for At-Home Yoga Exercises},
  booktitle = {Proc. ACM CHI},
  year = {2023},
}

@inproceedings{UIST_24_avaTTAR,
  author    = {Ma, Dizhi and Hu, Xiyun and Shi, Jingyu
               and Patel, Mayank and Jain, Rahul and Liu, Ziyi
               and Zhu, Zhengzhe and Ramani, Karthik},
  title     = {{avaTTAR}: Table Tennis Stroke Training with
               Embodied and Detached Visualization in
               Augmented Reality},
  booktitle = {Proc. ACM UIST},
  year      = {2024}
}

@inproceedings{ISMAR_25_AR_Motion_Guidance,
  author = {Kandel, Jade and Kasumarthi, Sriya and Tsalikis, Spiros and Duppen, Chelsea and Szafir, Daniel and Lewek, Michael and Fuchs, Henry and Szafir, Danielle},
  title = {Investigating Encoding and Perspective for Augmented Reality Motion Guidance},
  booktitle = {Proc. IEEE ISMAR},
  year = {2025},
}

@inproceedings{CHI_26_ViSTAR,
  author    = {Lee, Chunggi and Saiki, Hayato and Lin, Tica
               and Ikeda, Eiji and Suzuki, Kenji
               and Zhu-Tian, Chen and Pfister, Hanspeter},
  title     = {{ViSTAR}: Virtual Skill Training with Augmented
               Reality with {3D} Avatars and {LLM} Coaching Agent},
  booktitle = {Proc. ACM CHI},
  year      = {2026}
}

@article{liu2021object,
  author = {Liu, Dong and Wang, Xianwei and Cong, Ming and Du, Yu and Zou, Qiang and Zhang, Xiaomin},
  title = {Object Transfer Point Predicting Based on Human Comfort Model for Human-Robot Handover},
  journal = {IEEE Transactions on Instrumentation and Measurement},
  year = {2021},
}

@inproceedings{leusmann2025understanding,
  author = {Leusmann, Jan and Felder, Ludwig and Wang, Chao and Mayer, Sven},
  title = {Understanding Preferred Robot Reaction Times for Human-Robot Handovers Supported by a Deep Learning System},
  booktitle = {Proc. ACM/IEEE HRI},
  year = {2025},
}

@article{strabala2013seamless,
  author  = {Strabala, Kyle and Lee, Min Kyung and Dragan, Anca
             and Forlizzi, Jodi and Srinivasa, Siddhartha S.
             and Cakmak, Maya and Micelli, Vincenzo},
  title   = {Toward Seamless Human-Robot Handovers},
  journal = {Journal of Human-Robot Interaction},
  year    = {2013}
}

@inproceedings{grigore2013joint,
  author = {Grigore, Elena Corina and Eder, Kerstin I. and Pipe, Anthony G. and Melhuish, Chris and Leonards, Ute},
  title = {Joint Action Understanding Improves Robot-to-Human Object Handover},
  booktitle = {Proc. IEEE IROS},
  year = {2013},
}

@inproceedings{tulbure2026task,
  author = {Tulbure, Andreea and Scheidemann, Carmen and Steiner, Elias and Hutter, Marco},
  title = {Task-Oriented Robot-Human Handovers on Legged Manipulators},
  booktitle = {Proc. ACM/IEEE HRI},
  year = {2026},
}

@article{Li2026HospitalLogisticsRobots,
  author  = {Li, Mengwen and Liu, Xiaomei and Gao, Yu and Sun, Yuan and Li, Puyi and Zhou, Lilin and Wei, Mengyao and Li, Linjing},
  title   = {Application management and effectiveness analysis of intelligent logistics robots in hospital drug and specimen delivery scenarios},
  journal = {Scientific Reports},
  year    = {2026},
}

@misc{CDC_CLIA_specimens,
  author       = {{Centers for Disease Control and Prevention}},
  title        = {Collect Adult Blood Culture Sets},
  year         = {2026},
  month        = mar,
  day          = {31},
  howpublished = {\url{https://www.cdc.gov/lab-quality/php/preventing-adult-blood-culture-contamination/collect.html}},
  note         = {Laboratory Quality, Division of Laboratory Systems}
}

@article{Paliga2021Fluency,
  author  = {Paliga, Mateusz and Pollak, Anita},
  title   = {Development and validation of the fluency in human-robot interaction scale: A two-wave study on three perspectives of fluency},
  journal = {International Journal of Human-Computer Studies},
  year    = {2021}
}

@article{Liu_26_AR_HRC_Guidance,
  author  = {Liu, Changchun and Tang, Dunbing and Zhu, Haihua
             and Zhang, Zequn and Wang, Liping and Nie, Qingwei},
  title   = {{AR}-Assisted Human-Robot Collaborative Assembly
             System: Integrating Visual Language Model and Deep
             Reinforcement Learning for Task Planning and
             Seamless Interactive Guidance},
  journal = {Journal of Manufacturing Systems},
  year    = {2026}
}

@article{Bavelos_24_AR_HRC_RoadMaintenance,
  author  = {Angelos Christos Bavelos and Efthymios Anastasiou and Nikos Dimitropoulos and G. Oikonomou and Sotiris Makris},
  title   = {Augmented Reality-Based Method for Road Maintenance Operators in Human--Robot Collaborative Interventions},
  journal = {Computer-Aided Civil and Infrastructure Engineering},
  year    = {2024},
}

@article{entin1999adaptive,
  author  = {Elliot E. Entin and Daniel Serfaty},
  title   = {Adaptive Team Coordination},
  journal = {Human Factors},
  year    = {1999},
}

@article{mohammed2010metaphor,
  author  = {Susan Mohammed and Lori Ferzandi and Katherine Hamilton},
  title   = {Metaphor No More: A 15-Year Review of the Team Mental Model Construct},
  journal = {Journal of Management},
  year    = {2010},
}

@inproceedings{gervits2020genuine,
  author    = {Felix Gervits and Dean Thurston and Ravenna Thielstrom and Terry Fong and Quinn Pham and Matthias Scheutz},
  title     = {Toward Genuine Robot Teammates: Improving Human-Robot Team Performance Using Robot Shared Mental Models},
  booktitle = {Proc. AAMAS},
  pages     = {429--437},
  year      = {2020},
  publisher = {International Foundation for Autonomous Agents and Multiagent Systems}
}

@inproceedings{parekh2025highlevel,
  author    = {Sagar Parekh and Lauren Bramblett and Nicola Bezzo and Dylan P. Losey},
  title     = {Using High-Level Patterns to Estimate How Humans Predict a Robot will Behave},
  booktitle = {Proc. IEEE IROS},
  year      = {2025},
}

@article{nikolaidis2015improved,
  author  = {Stefanos Nikolaidis and Przemyslaw Lasota and Ramya Ramakrishnan and Julie Shah},
  title   = {Improved Human--Robot Team Performance through Cross-Training, an Approach Inspired by Human Team Training Practices},
  journal = {The International Journal of Robotics Research},
  year    = {2015},
}

@article{bramblett2023epistemic,
  author  = {Lauren Bramblett and Nicola Bezzo},
  title   = {Epistemic Planning for Multi-Robot Systems in Communication-Restricted Environments},
  journal = {Frontiers in Robotics and AI},
  year    = {2023},
}

@inproceedings{reasoner2025attention,
  author    = {Jonathan Reasoner and Lauren Bramblett and Nicola Bezzo},
  title     = {Attention-Based Higher-Order Reasoning for Implicit Coordination of Multi-Robot Systems},
  booktitle = {Proc. IEEE IROS},
  year      = {2025},
}

@inproceedings{gebelli2025personalised,
  author    = {Ferran Gebell{\'i} and Lavinia Hriscu and Raquel Ros and S{\'e}verin Lemaignan and Alberto Sanfeliu and Ana{\"i}s Garrell},
  title     = {Personalised Explainable Robots Using {LLM}s},
  booktitle = {Proc. ACM HRI},
  year      = {2025},
}

@inproceedings{he2016deep,
  author    = {He, Kaiming and Zhang, Xiangyu and Ren, Shaoqing and Sun, Jian},
  title     = {Deep Residual Learning for Image Recognition},
  booktitle = {Proc. IEEE CVPR},
  year      = {2016},
}

@inproceedings{gorishniy2025tabm,
  author    = {Gorishniy, Yury and Kotelnikov, Akim and Babenko, Artem},
  title     = {TabM: Advancing Tabular Deep Learning with Parameter-Efficient Ensembling},
  booktitle = {International Conference on Learning Representations (ICLR)},
  year      = {2025},
}

@misc{jiang2023rtmpose,
  author        = {Jiang, Tao and Lu, Peng and Zhang, Li and Ma, Ningsheng and Han, Rui and Lyu, Chengqi and Li, Yining and Chen, Kai},
  title         = {RTMPose: Real-Time Multi-Person Pose Estimation based on MMPose},
  year          = {2023},
  eprint        = {2303.07399},
  archivePrefix = {arXiv},
  primaryClass  = {cs.CV},
  doi           = {10.48550/arXiv.2303.07399}
}

@misc{jocher2026yolo26,
  title         = {Ultralytics YOLO26: Unified Real-Time End-to-End Vision Models},
  author        = {Jocher, Glenn and Qiu, Jing and Liu, Mengyu and Lyu, Shuai and Akyon, Fatih Cagatay and Kalfaoglu, Muhammet Esat},
  year          = {2026},
  eprint        = {2606.03748},
  archivePrefix = {arXiv},
  primaryClass  = {cs.CV},
  doi           = {10.48550/arXiv.2606.03748}
}

@misc{unitree-go2-soavc_dataset,
  title        = {unitree go2 Dataset},
  author       = {heejin},
  year         = {2026},
  publisher    = {Roboflow},
  journal      = {Roboflow Universe},
  type         = {Open Source Dataset},
  howpublished = {\url{https://universe.roboflow.com/heejin-icg8e/unitree-go2-soavc}}
}

@inproceedings{ye2022ostrack,
  title     = {Joint Feature Learning and Relation Modeling for Tracking: A One-Stream Framework},
  author    = {Ye, Botao and Chang, Hong and Ma, Bingpeng and Shan, Shiguang and Chen, Xilin},
  booktitle = {European Conference on Computer Vision (ECCV)},
  year      = {2022},
  publisher = {Springer}
}

@inproceedings{wang2025orientanything,
  title     = {Orient Anything: Learning Robust Object Orientation Estimation from Rendering 3D Models},
  author    = {Wang, Zehan and Zhang, Ziang and Pang, Tianyu and Du, Chao and Zhao, Hengshuang and Zhao, Zhou},
  booktitle = {International Conference on Machine Learning (ICML)},
  year      = {2025},
  publisher = {PMLR}
}

@article{aristidou2011fabrik,
  author  = {Aristidou, Andreas and Lasenby, Joan},
  title   = {{FABRIK}: A Fast, Iterative Solver for the Inverse Kinematics Problem},
  journal = {Graphical Models},
  year    = {2011},

}

@article{macenski2022ros2,
  author  = {Steven Macenski and Tully Foote and Brian Gerkey and Chris Lalancette and William Woodall},
  title   = {Robot Operating System 2: Design, Architecture, and Uses in the Wild},
  journal = {Science Robotics},
  year    = {2022}
}

@inproceedings{yu2020perspective,
  author = {Yu, Xingyao and Angerbauer, Katrin and Mohr, Peter
            and Kalkofen, Denis and Sedlmair, Michael},
  title = {Perspective Matters: Design Implications for Motion
           Guidance in Mixed Reality},
  booktitle = {Proc. IEEE ISMAR},
  year = {2020}
}

@article{ortenzi2021object,
  author = {Ortenzi, Valerio and Cosgun, Akansel and Pardi, Tommaso
            and Chan, Wesley P. and Croft, Elizabeth and Kulic, Dana},
  title = {Object Handovers: A Review for Robotics},
  journal = {IEEE Transactions on Robotics},
  year = {2021}
}

@article{javaheri2025assessing,
  title={Assessing the Feasibility of Using {Apple Vision Pro} While Performing Medical Precision Tasks: Controlled User Study},
  author={Javaheri, Hamraz and Rey, Vitor Fortes and Lukowicz, Paul and Stavrou, Gregor A and Karolus, Jakob and Ghamarnejad, Omid},
  journal={JMIR XR and Spatial Computing},
  year={2025}
}

@article{robot2025speaking,
  title={Speaking versus touching: How consumers respond to robot communication modality in hospitality services},
  author={Liu, Canmian and Zhang, Lu and Liu, Xin and Liang, Shengyuan and Zhu, Tengteng},
  journal={International Journal of Hospitality Management},
  year={2025}
}

@inproceedings{kim2026speechless,
  title={{SpeechLess}: Micro-utterance with Personalized Spatial Memory-aware Assistant in Everyday Augmented Reality},
  author={Kim, Yoonsang and Jadeja, Devshree and Pradhan, Divyansh and Yang, Yalong and Kaufman, Arie E.},
  booktitle={Proc. IEEE VR},
  year={2026}
}

@article{kowalczuk2024impact,
  title={The impact of self-conscious emotions on the continuance intention of digital voice assistants in private and public contexts},
  author={Kowalczuk, Pascal and Musial, Jennifer},
  journal={Computers in Human Behavior Reports},
  year={2024}
}

@article{birk2022survey,
  title={A Survey of Underwater Human-Robot Interaction (U-HRI)},
  author={Birk, Andreas},
  journal={Current Robotics Reports},
  year={2022}
}

@article{paul2023survey,
  title={A survey of technologies supporting design of a multimodal interactive robot for military communication},
  author={Paul, Sheuli},
  journal={Journal of Defense Analytics and Logistics},
  year={2023}
}

@inproceedings{dewangan2024realtime,
  title={Real-Time Dynamic Gesture Recognition for Human-Robot Collaboration in Rescue Operations},
  author={Dewangan, Shefali and Origanti, Vamsi Krishna and Kirchner, Frank},
  booktitle={Proc. IEEE SSRR},
  year={2024}
}

@article{cavalcanti2019usability,
  author = {Cavalcanti, Virg{\'i}nia Carrazzone and Ferreira, Maria Iziane de Santana and Teichrieb, Veronica and Barioni, Ricardo Rossiter and Correia, Walter Franklin Marques and Da Gama, Alana Elza Fontes},
  title = {Usability and Effects of Text, Image and Audio Feedback on Exercise Correction During Augmented Reality Based Motor Rehabilitation},
  journal = {Computers \& Graphics},
  year = {2019},
}

\end{document}